\documentclass[10pt,letterpaper]{article}
\usepackage{fix-cm}
\usepackage[T1]{fontenc}
\usepackage{times}
\usepackage[margin=1in]{geometry}

\usepackage{amsmath,amsfonts,bm}

\def\eqref#1{equation~\ref{#1}}

\def\1{\bm{1}}

\DeclareMathAlphabet{\mathsfit}{\encodingdefault}{\sfdefault}{m}{sl}
\SetMathAlphabet{\mathsfit}{bold}{\encodingdefault}{\sfdefault}{bx}{n}

\usepackage{url}
\usepackage{graphicx}
\usepackage{booktabs}
\usepackage{subcaption}
\usepackage{amssymb}
\usepackage{xcolor}
\usepackage{microtype}
\usepackage[authoryear,round]{natbib}
\setcitestyle{authoryear,round,citesep={;},aysep={,},yysep={;}}
\usepackage[hidelinks]{hyperref}
\hypersetup{
    pdftitle={Mixture of Primitives: Fine-Grained Expert Sharing for Generative Visual Perception in Unified Multimodal Models},
    pdfauthor={Xiaoran Xu, Xuesong Yang, Ziyi Chen, Shichu Sun, Yifan Xu, Zonghao Guo, Xiaoshan Yang, Xu Han, Maosong Sun, Changsheng Xu},
    pdfsubject={Generative visual perception and fine-grained expert sharing},
    pdfkeywords={Mixture of Primitives, unified multimodal models, generative visual perception}
}
\title{\LARGE\bfseries Mixture of Primitives: Fine-Grained Expert Sharing for Generative Visual Perception in Unified Multimodal Models}
\author{\parbox{\dimexpr\textwidth-2\tabcolsep\relax}{\centering
    \normalsize
    Xiaoran Xu\textsuperscript{1,2}, Xuesong Yang\textsuperscript{1,3}, Ziyi Chen\textsuperscript{4}, Shichu Sun\textsuperscript{2,5},\\[3pt]
    Yifan Xu\textsuperscript{1}, Zonghao Guo\textsuperscript{4,*}, Xiaoshan Yang\textsuperscript{1,*}, Xu Han\textsuperscript{4},\\[3pt]
    Maosong Sun\textsuperscript{4}, Changsheng Xu\textsuperscript{1}\\[8pt]
    \footnotesize
    \textsuperscript{1}Institute of Automation, Chinese Academy of Sciences\\
    \textsuperscript{2}School of Advanced Interdisciplinary Sciences, Chinese Academy of Sciences\\
    \textsuperscript{3}School of Electronic, Chinese Academy of Sciences\\
    \textsuperscript{4}Tsinghua University\\  
    \textsuperscript{5}Institute of Software, Chinese Academy of Sciences\\[6pt]
\textsuperscript{*}Co-corresponding authors: Zonghao Guo, Xiaoshan Yang.
}}

\date{}
\begin{document}

\maketitle

\begin{abstract}
Unified multimodal models (UMMs) increasingly support dense visual perception through image generation, an emerging setting that we refer to as Generative Visual Perception (GVP). While GVP tasks share a common generative interface, they require distinct visual transformations to produce task-specific outputs, motivating task-dependent specialization while preserving shared representations.
Mixture-of-experts (MoE) provides a natural mechanism for introducing this conditional specialization through routed experts, but conventional MoE parameterization couples routing decisions with expert-level parameter ownership, requiring each expert to maintain an independent copy of its full transformation. Such coupling restricts parameter ownership to the expert level. We propose Mixture of Primitives (MoP), a fine-grained expert-sharing mechanism that decouples routing identity from parameter ownership by selectively sharing internal channel-group primitives across experts, enabling fine-grained parameter sharing while preserving route-specific transformations.
We mainly validate MoP on Cheers, a pretrained UMM, forming Vision-Cheers, which achieves competitive performance with task-specific models while retaining image generation and multimodal understanding capabilities, and further validate MoP on Bagel for cross-architecture generality. Our code is available at https://github.com/startracker0/Mixture-of-Primitives.
\end{abstract}

\section{Introduction}
Unified multimodal models (UMMs) combine visual understanding and image generation within a single framework \citep{chameleonteam2024chameleon,pmlr-v235-xu24ab,xie2025showo,diao2026sensenova,zhang2026cheers}. Their shared generative interface also supports dense perception through generated visual targets \citep{han2026vision,gabeur2026image}. We refer to this setting as Generative Visual Perception (GVP), where heterogeneous dense prediction tasks are unified through a common generative interface \citep{wang2023painter,xiao2024omnigen,lin2025pixwizard,han2026vision}.

\begin{figure*}[t]
    \centering
    \includegraphics[width=\textwidth]{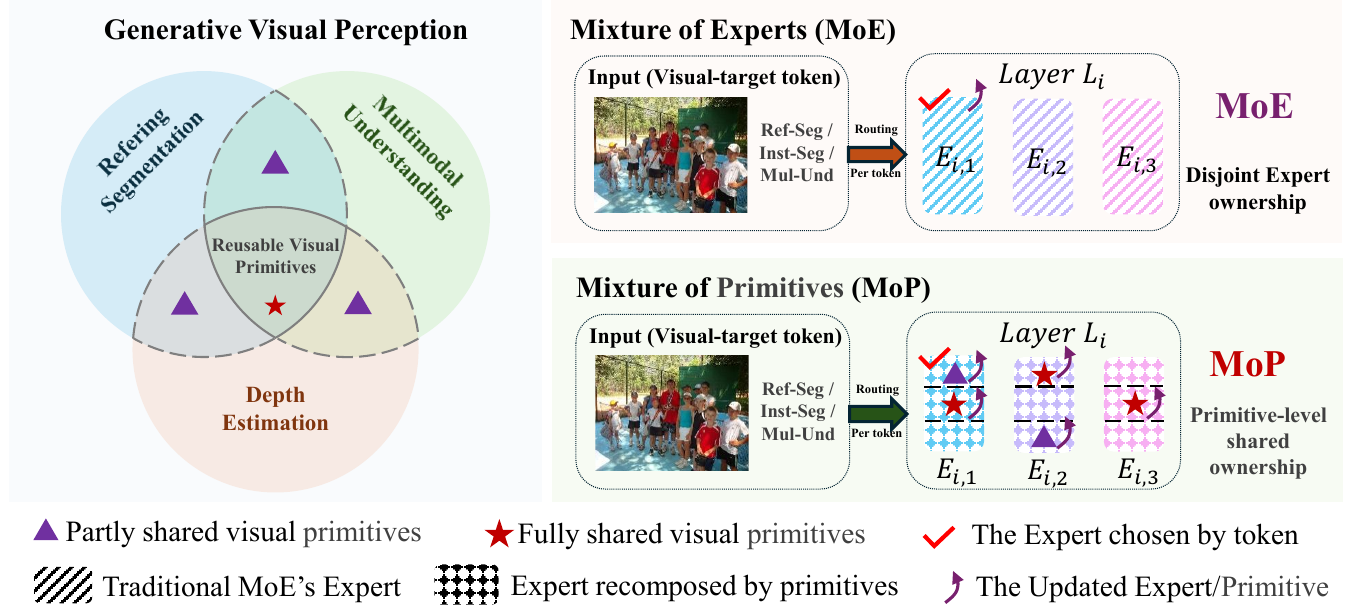}
    \caption{
    \textbf{From disjoint expert ownership to primitive-level shared ownership.}
    Left: conceptual motivation for reusing transformations across GVP tasks. Top right: conventional MoE uses per-token Top-1 routing with disjoint residual experts. Bottom right: MoP shares experts' parameter groups across routes. Expert routing identities and activated residual width remain unchanged.
    }
    \label{fig:overview}
\end{figure*}

Although GVP exposes heterogeneous dense prediction tasks through a common generative interface, adapting a single shared transformation to all of them forces different supervision signals to update the same parameters. Prior work on multi-task learning shows that such tasks can exhibit conflicting optimization signals and benefit from task-dependent specialization \citep{yu2020gradient,fifty2021efficiently,chen2023modsquad}. 
This motivates introducing sparse routed experts on top of the shared UMM pathway to obtain specialized residual transformations while retaining the common backbone \citep{wu2022residual}. 
Yet specialization need not imply fully disjoint internal computation. Prior multi-task vision studies have shown that related visual tasks exhibit nontrivial transfer relationships and often benefit from selectively sharing intermediate representations or network components \citep{misra2016cross,zamir2018taskonomy,liu2019end,sun2020adashare}. This suggests that some internal computations may be reusable across task-dependent routes. Conventional MoEs nevertheless bind routing identity to parameter ownership: selecting a route also selects an entirely expert.
As a result, potentially reusable transformations remain isolated across routes, while sharing entire experts would unnecessarily couple transformations that require route-specific adaptation. Figure~\ref{fig:overview} illustrates the granularity mismatch between expert-level routing with disjoint parameter ownership and the primitive-level sharing structure inherent in generative visual perception tasks, and motivates our central question: \emph{How should routed experts share internal parameters when routing identity and parameter ownership need not coincide?}

Our answer is to move the unit of sharing from whole experts to finer-grained internal components. We call these components primitives: fine-grained channel groups that provide the unit of parameter ownership and can be selectively shared across routes. MoP identifies corresponding primitives across experts and selectively shares their parameters according to their compatibility.

Built on pretrained UMMs, we scale Cheers~\citep{zhang2026cheers}, a relatively compact UMM, with MoP to support dense GVP, native image generation, and multimodal understanding within a single checkpoint. We further validate MoP on Bagel~\citep{deng2025bagel} to demonstrate cross-architecture generalization. The resulting models are evaluated across referring segmentation, monocular depth estimation, image generation, and multimodal understanding, demonstrating broad capability without task-specific model variants. Our contributions are:

\begin{itemize}
    \item We propose Mixture of Primitives (MoP), a fine-grained expert-sharing method that decouples routing from parameter ownership and improves GVP with fewer residual parameters.

    \item We apply MoP to Cheers, yielding Vision-Cheers, which achieves competitive dense perception while preserving generation and multimodal understanding. We further validate MoP on Bagel, demonstrating cross-architecture generalization.

    \item We construct a 38.27M multimodal training stream that unifies dense perception, image generation, and multimodal understanding, enabling the development of unified multimodal models with both generative and perceptual capabilities.
\end{itemize}

\section{Related Work}

\subsection{Unified Multimodal Models and Generative Perception}
Painter, SegGPT, and InstructCV formulate heterogeneous perception tasks as conditional image generation \citep{wang2023painter,wang2023seggpt,gan2024instructcv}, while Vision Banana and SenseNova-Vision extend this interface to structured, dense, and 3D outputs \citep{gabeur2026image,han2026vision}. Unified multimodal models further combine visual understanding and generation within shared architectures and objectives \citep{chameleonteam2024chameleon,wang2026emu3,xie2025showo,zhou2025transfusion,wu2025janus,liang2025mixture,diao2026sensenova}. These works establish a shared generative interface for heterogeneous visual tasks, but do not address how conditional expert parameters should be shared once route-specific specialization is introduced. Built on Cheers \citep{zhang2026cheers}, Vision-Cheers focuses on this parameter-sharing problem within the shared GVP pathway.

\subsection{Routed Experts and Parameter Sharing}
MoEs route tokens among expert transformations \citep{shazeer2017outrageously,lepikhin2020gshard,fedus2022switch}, while multi-task experts and adapter mixtures combine shared computation with routed adaptation \citep{wang2022m3vit,chen2023adamv,chen2023modsquad,pfeiffer2021adapterfusion,wang2022adamix,shen2024mixlora}. Prior work also explores sharing across experts: DeepSeekMoE introduces always-active shared experts, Residual MoE models experts as deviations from shared computation \citep{dai2024deepseekmoe,wu2022residual}, MC-SMoE aligns and merges sparse experts \citep{li2024merge}, and PCoMoE composes finer-grained projection paths at inference \citep{gan2026pcomoe}. In contrast, MoP preserves expert-level routing and active computation, and instead changes parameter ownership within each routed expert, allowing selected internal primitives to be shared while others remain route-specific.

\section{Method}
\label{sec:method}

\subsection{Problem Definition of Generative Visual Perception}
\label{sec:preliminaries}

Unlike conventional perception models that directly predict task-specific outputs, generative visual perception (GVP) represents each prediction target as an image and solves heterogeneous perception tasks through a shared visual-generation pathway~\citep{gabeur2026image,han2026vision}. For task \(a\), a renderer \(\rho_a\) converts the annotation \(y_a\) into a visual target \(x_a^{\mathrm{tar}}=\rho_a(y_a)\). Given an input image \(I\) and task instruction \(u_a\), the unified multimodal model \(G_\theta\), parameterized by \(\theta\), generates the corresponding visual target,
\begin{equation}
    \hat x_a^{\mathrm{tar}} = G_\theta(I,u_a), \qquad
    \hat y_a = \delta_a(\hat x_a^{\mathrm{tar}}),
\end{equation}
where \(\delta_a\) maps the generated visual target back to the task prediction. Thus, tasks share the same generative interface while differing in target rendering and decoding. Appendix~\ref{app:task_protocols} specifies the task-specific rendering and evaluation protocols like referring segmentation and depth estimation.

\subsection{Overview and Two-stage Optimization}
\label{sec:method_overview}

Adapting a UMM to heterogeneous GVP tasks may benefit from specialized visual transformations, as different tasks can induce conflicting optimization signals when sharing the same pathway. Meanwhile, these tasks operate on related visual representations and may benefit from reusable computations.

\begin{figure*}[t]
    \centering
    \includegraphics[width=\textwidth]{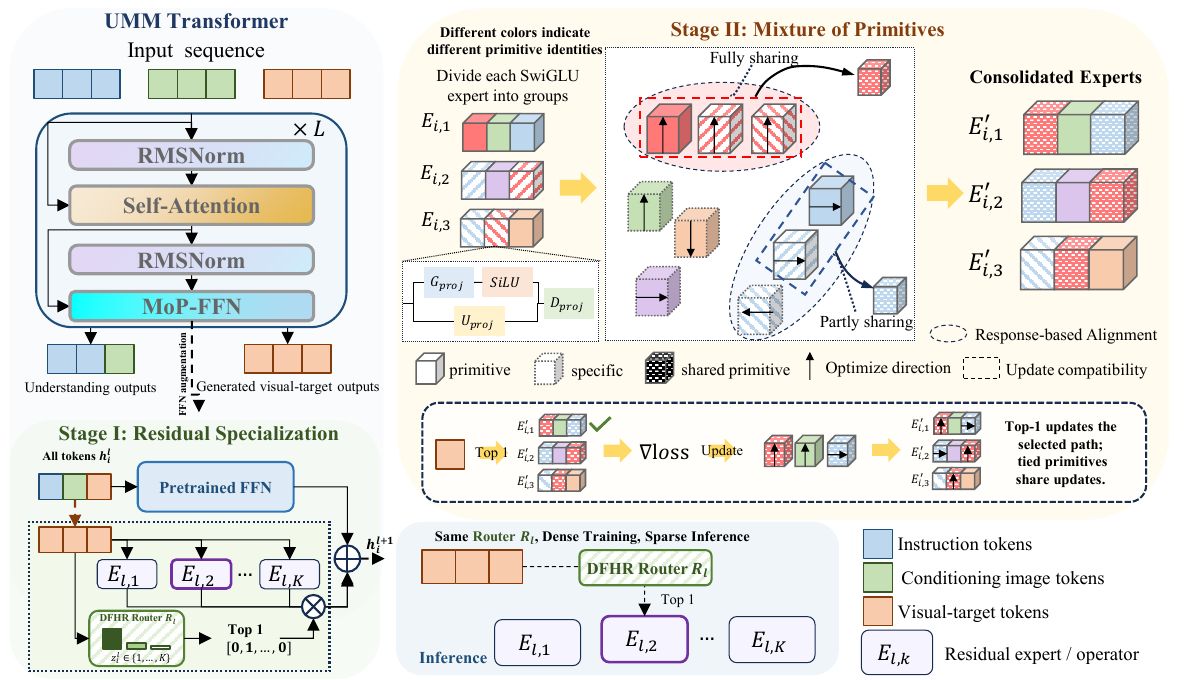}
    \caption{
    \textbf{Overview of our two-stage residual-expert framework with Mixture of Primitives (MoP).}
    Residual experts are inserted alongside the pretrained FFNs at routed layers of the UMM. In Stage I, sparse routing learns specialized residual experts with disjoint parameter ownership. In Stage II, MoP matches candidate primitive groups by their responses and selects parameter sharing using compatibility. The resulting experts retain the same router and are used for sparse inference.
    }
    \label{fig:corep_architecture}
\end{figure*}

As shown in Figure~\ref{fig:corep_architecture}, we build a residual-expert framework with Mixture of Primitives (MoP) to balance expert specialization and parameter sharing. 
Stage~1 learns specialized residual experts with disjoint parameter ownership, providing informative responses and update signatures for selecting shared primitives in Stage~2. Stage~2 then reorganizes parameter ownership at the primitive level and adapts the experts to the resulting sharing structure.

\subsection{Stage 1: Residual Expert Specialization}
\label{sec:residual_specialization}

\subsubsection{Routed Expert Construction}
\label{sec:routed_expert_construction}

At each routed layer, the pretrained FFN supplies shared computation, while a set of residual experts provides route-dependent responses. Let $\ell\in\mathcal L_r$ index routed layers, $i$ index tokens, and $k\in[K]=\{1,\ldots,K\}$ index experts. We write $h_i^\ell=\operatorname{RMSNorm}(s_i^\ell)$ for the normalized token state and $m_i\in\{0,1\}$ for the visual prediction target. The pretrained FFN is denoted by $F_\ell$, and $\Delta_i^\ell$ denotes the added residual response. Appendix~\ref{app:method_details} gives the complete token update.
Each residual expert $E_{\ell,k}$'s gate/up parameters are randomly initialized. These parameters are independently owned across experts in Stage 1. For each token, the router produces probabilities $p_i^\ell$, selects $z_i^\ell=\arg\max_k p_{i,k}^\ell$, and yields the one-hot vector $q_{i,k}^\ell=\mathbf 1[k=z_i^\ell]$.

\subsubsection{Expert Specialization}
\label{sec:expert_specialization}
\label{sec:dense_feedback}

Stage 1 jointly trains the disjoint residual experts and their router using dense-feedback hard routing (DFHR), inspired by \citep{bengio2013estimating}. For candidate response $e_{i,k}^\ell=E_{\ell,k}(h_i^\ell)$, an output-side straight-through estimator gives
\begin{equation}
    \hat q_i^\ell=q_i^\ell+p_i^\ell-\operatorname{sg}(p_i^\ell),
    \qquad
    \Delta_i^\ell=m_i\sum_{k=1}^{K}\hat q_{i,k}^\ell e_{i,k}^\ell,
    \label{eq:dense_feedback}
\end{equation}
where $\operatorname{sg}(\cdot)$ denotes stop-gradient. All $K$ candidate responses inform the router during training, while the forward value and expert task gradients follow the selected path. The visual-target indicator restricts the residual response to visual tokens. Appendix~\ref{app:method_details} derives the router gradient and defines the routing controls.

Task supervision and router regularization allow the independently parameterized experts to specialize under routing. The resulting checkpoint is the source for MoP construction: its expert responses support group alignment, and its gate/up update signatures guide ownership induction. The specialization experts also serve as frozen teachers during Stage-2 recovery. Initialization details of residual experts are provided in Appendix~\ref{app:residual_initialization}.

\subsection{Stage 2: Mixture of Primitives}
\label{sec:primitive_scopes}

\subsubsection{Primitive Definition and Alignment}
\label{sec:primitive_alignment}

A primitive is the unit of parameter sharing in MoP. We instantiate it as a fixed-width group along the intermediate dimension of each SwiGLU residual expert, consisting of the corresponding gate/up rows and down-projection columns. We use $K=3$ experts and $G=4$ primitives per expert, yielding 1,120 channels per primitive (Appendix~\ref{app:operator_analysis}).

Independent specialization does not align primitive indices across experts. We therefore match groups by their responses before comparing update compatibility.

Specifically, we collect response statistics for each primitive on a calibration set and construct pairwise matching costs between each expert and a reference expert (expert~1), which is chosen arbitrarily. Hungarian matching~\citep{gerards1995matching} finds the minimum-cost one-to-one assignment, yielding a permutation of primitive groups. The resulting permutation is applied jointly to the corresponding gate/up row blocks and down-projection columns, preserving the expert function and the channel order within each group. This establishes group-level correspondences for subsequent gradient-based compatibility assessment and parameter sharing. Alignment statistics are reported in Appendix~\ref{app:alignment_statistics}.

\subsubsection{Primitive Ownership Induction}
\label{sec:primitive_ownership}

After alignment, MoP determines the ownership of each primitive. Experts in the same ownership group share the corresponding gate/up parameters, while their down projections remain route-specific.

Let $K$ denote the number of experts. For each primitive, we group the $K$ experts into disjoint ownership groups
$\pi=\{B_1,\ldots,B_m\}$, where every expert belongs to exactly one group. Each group $B_j$ contains experts that share one gate/up parameter copy. We use $\Pi_K$ to denote the set of all possible ownership partitions over
$K$ experts. The fully private partition is $\pi_{\mathrm{priv}}=\{\{1\},\ldots,\{K\}\}$.

MoP infers ownership from gate/up update compatibility. Let $\mathcal I_{\mathrm{cal}}$ index visual tokens in the calibration set and $r_i^\ell=\partial\mathcal L_{\mathrm{task}}/\partial\Delta_i^\ell$ denote the upstream residual gradient. For primitive $g$ of expert $k$ at layer $\ell$, we compute
\begin{equation}
    \upsilon_{\ell,g,k}=\operatorname{norm}\!\left(
    \operatorname{vec}\!\begin{bmatrix}
    \displaystyle\sum_{i\in\mathcal I_{\mathrm{cal}}}
    \nabla_{W^{\ell,g,k}_{\mathrm{gate}}}
    \left\langle\operatorname{sg}(r_i^\ell),P_{\ell,g,k}(h_i^\ell)\right\rangle\\[3pt]
    \displaystyle\sum_{i\in\mathcal I_{\mathrm{cal}}}
    \nabla_{W^{\ell,g,k}_{\mathrm{up}}}
    \left\langle\operatorname{sg}(r_i^\ell),P_{\ell,g,k}(h_i^\ell)\right\rangle
    \end{bmatrix}\right),
    \label{eq:gradient_signature}
\end{equation}
where $P_{\ell,g,k}(h_i^\ell)$ is the aligned primitive response, $W^{\ell,g,k}_{\mathrm{gate/up}}$ are its gate/up parameters,
$\operatorname{sg}$ denotes stop-gradient, $\operatorname{vec}$ concatenates the gradient blocks, and $\operatorname{norm}(x)=x/(\|x\|_2+\epsilon)$. Pairwise update compatibility is
\begin{equation}
C^{\mathrm{upd}}_{\ell,g}(k,k')
=
\left\langle
\upsilon_{\ell,g,k},
\upsilon_{\ell,g,k'}
\right\rangle .
\label{eq:update_compatibility}
\end{equation}
The down projection participates in $P_{\ell,g,k}$ but is excluded from the update signature because its ownership remains route-specific.
By evaluating all candidates on the same calibration tokens and upstream gradients, Eq.~\ref{eq:gradient_signature} measures local update compatibility independently of current routing assignments.

For a candidate partition $\pi\in\Pi_K\setminus\{\pi_{\mathrm{priv}}\}$, we score its weakest compatibility among all shared blocks:
\begin{equation}
S_{\ell,g}(\pi)
=
\min_{\substack{
B\in\pi,\ |B|>1\\
k<k',\ k,k'\in B
}}
C^{\mathrm{upd}}_{\ell,g}(k,k'),
\label{eq:partition_score}
\end{equation}
where $B$ denotes a block of experts that would share parameters. A partition is admissible when $S_{\ell,g}(\pi)\ge\tau(\pi)$, where $\tau(\pi)$ is its sharing threshold. 

For each primitive, $\operatorname{Select}$ chooses the coarsest admissible partition, i.e., the partition with the fewest ownership blocks; ties are broken by $S_{\ell,g}(\pi)$. If no non-private partition is admissible, it assigns $\pi_{\mathrm{priv}}$. A layerwise budget $b\le G$ retains at most $b$ non-private assignments and sets the remainder to
$\pi_{\mathrm{priv}}$:
\begin{equation}
(\pi_{\ell,1},\ldots,\pi_{\ell,G})
=
\operatorname{Select}_{\tau,b}(\mathbf C^\ell)
\in\Pi_K^G,
\label{eq:scope_selection}
\end{equation}
where $\mathbf C^\ell$ collects the pairwise compatibility matrices $\big[C^{\mathrm{upd}}_{\ell,g}(k,k')\big]_{k,k'=1}^{K}$ for $g=1,\ldots,G$. Appendix~\ref{app:partition_selector} gives the detailed selection procedure.

\subsection{Primitive-level Parameter Sharing and Recovery}
\label{sec:parameter_sharing_recovery}

Given the ownership partitions $\{\pi_{\ell,g}\}$ selected above, we first instantiate the corresponding parameter sharing and then recover the consolidated model. For each block $B\in\pi_{\ell,g}$, experts in $B$ share one gate projection $W^{\ell,g,B}_{\mathrm{gate}}$ and one up projection $W^{\ell,g,B}_{\mathrm{up}}$, while each expert $k$ retains its own down projection $W^{\ell,g,k}_{\mathrm{down}}$. Let $B_{\ell,g}(k)$ denote the block containing expert $k$. The resulting residual expert is
\begin{equation}
E_{\ell,k}(h)
=
\sum_{g=1}^{G}
W^{\ell,g,k}_{\mathrm{down}}
\left[
\operatorname{SiLU}\!\left(
W^{\ell,g,B_{\ell,g}(k)}_{\mathrm{gate}}h
\right)
\odot
W^{\ell,g,B_{\ell,g}(k)}_{\mathrm{up}}h
\right].
\label{eq:overlap_expert}
\end{equation}

We instantiate this sharing by averaging the aligned Stage-1 gate/up parameters within each ownership block, yielding a symmetric initialization that minimizes squared deviation from the original parameter copies. The aligned down projections are inherited directly from Stage~1 and remain route-specific.

Since parameter sharing changes the specialized experts learned in Stage~1, we further perform a recovery stage to adapt the consolidated model while keeping the ownership partitions fixed. In addition to the task objective and router regularization, we distill the residual responses of the frozen Stage-1 experts to preserve their learned specialization while adapting to the new sharing structure.

\subsection{Training Objective and Inference}
\label{sec:objective_complexity}

\paragraph{Training Objective.}
Our two-stage optimization first learns specialized residual transformations and then adapts them to the induced primitive-sharing structure. In Stage~1, we optimize
\begin{equation}
\mathcal L_{\mathrm{S1}}
=
\mathcal L_{\mathrm{task}}
+
\lambda_{\mathrm{r}}\mathcal L_{\mathrm{router}},
\end{equation}
where $\mathcal L_{\mathrm{task}}$ provides task supervision and
$\mathcal L_{\mathrm{router}}$ regularizes sparse routing. Primitive ownership is then induced from the specialized experts and kept fixed thereafter. Stage~2 optimizes
\begin{equation}
\mathcal L_{\mathrm{S2}}
=
\mathcal L_{\mathrm{task}}
+
\lambda_{\mathrm{r}}\mathcal L_{\mathrm{router}}
+
\lambda_{\mathrm{d}}\mathcal L_{\mathrm{distill}},
\end{equation}
where $\mathcal L_{\mathrm{distill}}$ preserves the residual responses learned in Stage~1 while adapting the model to the consolidated parameter-sharing structure. Both stages use DFHR (Section~\ref{sec:dense_feedback}); full loss definitions are provided in Appendix~\ref{app:training_objective}.

\paragraph{Inference.}
At inference, the router selects one residual expert for each visual token at every routed layer, and only the selected route is evaluated. Primitive-level sharing changes parameter ownership but not the active residual width, so the model retains Top-1 sparse inference with unchanged nominal residual FLOPs.

\section{Experiments}
\label{sec:experiments}
We evaluate the breadth of the Vision-Cheers checkpoint in Table~\ref{tab:main_results} and the effect of MoP under matched continuation in Section~\ref{sec:two_stage_ablation}, followed by ownership-topology analysis. Furthermore, we also validate whether MoP generalizes beyond Cheers using Bagel in Table~\ref{tab:bagel_mop}.

\subsection{Experimental Setup}
\label{sec:implementation_details}
Vision-Cheers is trained on a large-scale multimodal corpus covering dense perception, generation, and understanding tasks. Detailed training configurations, dataset composition, parameter accounting, evaluation protocols, and release information are provided in Appendix~\ref{app:final_training_data} and related appendices. The dataset and implementation will be released upon publication.

\paragraph{Evaluation protocols.}
Controlled comparisons use identical prediction and evaluation pipelines across variants. Referring segmentation is evaluated on RefCOCO and RefCOCOg validation splits, and depth estimation reports AbsRel and $\delta_1$ on NYUv2. External reference results follow their published protocols.

\paragraph{Implementation.}
Construction details, training procedures, and infrastructure configurations are provided in Appendices~\ref{app:method_details} and Appendices \ref{app:compute_infrastructure}.

\begin{table*}[t]
    \centering
    \caption{
    Capabilities of a single Vision-Cheers checkpoint across
    (a) image generation and multimodal understanding,
    (b) referring segmentation, and
    (c) monocular depth estimation.
    Panel (a) compares Vision-Cheers against general-purpose generation
    and multimodal systems, while panels (b,c) compare with task-focused
    perception models.
    Parameter superscripts denote total ($\mathrm{T}$),
    active ($\mathrm{A}$), or backbone-only ($\mathrm{B}$) counts.
    $^{\mathrm{F}}$ denotes Task-focused perception model, and $^{\mathrm{G}}$ means generalist generative perception model.
    }
    \label{tab:main_results}

    \fontsize{7.5}{9.5}\selectfont
    \setlength{\tabcolsep}{2.0pt}
    \renewcommand{\arraystretch}{1.25}

    \textbf{\strut(a) Image generation and multimodal understanding}
    \par\smallskip

    \begin{tabular}{@{}lccccccccccc@{}}
        \toprule
        &
        &
        \multicolumn{4}{c}{\textbf{Image generation} ($\uparrow$)}
        &
        \multicolumn{6}{c}{\textbf{Multimodal understanding} ($\uparrow$)}
        \\
        \cmidrule(lr){3-6}
        \cmidrule(lr){7-12}

        Model
        & $P_{\mathrm{active}}$
        & Single Obj.
        & Counting
        & Position
        & Overall
        & MMStar
        & MMMU
        & POPE
        & AI2D
        & OCR
        & Chart
        \\
        \midrule

        SD3-Medium\citep{esser2024scaling}
        & 2B
        & 0.99 & 0.72 & 0.33 & 0.74
        & -- & -- & -- & -- & -- & --
        \\

        Qwen2-VL\citep{wang2024qwen2}
        & 2B
        & -- & -- & -- & --
        & 48.0 & 41.1 & -- & 74.7 & 80.9 & 73.5
        \\

        Emu3\citep{wang2024emu3}
        & 8B
        & 0.99 & 0.42 & 0.49 & 0.66
        & -- & 31.6 & 85.2 & 70.0 & 68.7 & 68.6
        \\

        Show-o2\citep{xie2026show}
        & 1.5B
        & 0.99 & 0.55 & 0.46 & 0.73
        & 43.4 & 37.1 & -- & 69.0 & 24.5 & 40.0
        \\

        JanusFlow\citep{ma2025janusflow}
        & 1.3B
        & -- & -- & -- & 0.63
        & 40.6 & 29.3 & 88.0 & 54.2 & 53.2 & 64.6
        \\

        Janus-Pro\citep{chen2025janus}
        & 1.5B
        & 0.98 & 0.51 & 0.65 & 0.73
        & 43.1 & 36.3 & 86.2 & 64.5 & 48.7 & 23.4
        \\

        Harmon\citep{wu2025harmonizing}
        & 1.5B
        & 0.99 & 0.66 & 0.74 & 0.76
        & 35.3 & 38.9 & 87.6 & 57.0 & 11.2 & 29.8
        \\

        Tar\citep{han2026vision}
        & 1.5B
        & 0.99 & 0.76 & 0.57 & 0.76
        & -- & 36.0 & 88.4 & -- & -- & --
        \\

        Cheers\citep{zhang2026cheers}
        & 1.5B
        & 0.98 & 0.65 & 0.63 & 0.78
        & 50.9 & 36.0 & 87.9 & 74.4 & 58.4 & 75.7
        \\

        \addlinespace[2pt]
        \midrule

        Vision-Cheers
        & $3\text{B}^{\mathrm{A}}$
        & 0.98 & 0.73 & 0.85 & 0.85
        & 53.0 & 37.8 & 88.6 & 75.5 & 64.2 & 79.1
        \\

        \bottomrule
    \end{tabular}

    \medskip

    \begin{minipage}[t]{0.49\textwidth}
        \centering
        \textbf{\strut(b) Referring segmentation (cIoU$\uparrow$)}
        \par\smallskip
    
        \begin{tabular}{@{}lccc@{}}
            \toprule
            Method & Params. & RefCOCO & RefCOCOg \\
            \midrule
    
            \multicolumn{4}{c}{\textit{Open-source models}} \\
            \addlinespace[2pt]
    
            LISA-7B$^{\mathrm{F}}$\citep{lai2024lisa}
            & $7.70\text{B}^{\mathrm{T}}$
            & 74.1 & 66.4 \\
    
            LISA-7B (ft)$^{\mathrm{F}}$\citep{lai2024lisa}
            & $7.70\text{B}^{\mathrm{T}}$
            & 74.9 & 67.9 \\
    
            PixelLM$^{\mathrm{F}}$\citep{ren2024pixellm}
            & $13\text{B}^{\mathrm{T}}$
            & 72.7 & 65.8 \\
    
            Text4Seg$^{\mathrm{F}}$\citep{lan2025text4seg}
            & $8\text{B}^{\mathrm{B}}$
            & 79.2 & 74.0 \\
    
            Seg-R1$^{\mathrm{F}}$\citep{you2025seg}
            & $3\text{B}^{\mathrm{T}}$
            & 58.7 & 57.9 \\
    
            PaDT$^{\mathrm{F}}$\citep{su2026patch}
            & $3.8\text{B}^{\mathrm{T}}$
            & 76.1 & 70.5 \\
    
            Vision-Cheers$^{\mathrm{G}}$
            & $3\text{B}^{\mathrm{A}}$
            & 73.5 & 69.0 \\
    
            \addlinespace[3pt]
            \midrule
            \multicolumn{4}{c}{\textcolor{black!45}{\textit{Closed-source model}}} \\
            \addlinespace[2pt]
    
            \textcolor{black!45}{Vision Banana$^{\mathrm{G}}$\citep{gabeur2026image}}
            & \textcolor{black!45}{--}
            & \textcolor{black!45}{--}
            & \textcolor{black!45}{73.8} \\
    
            \bottomrule
        \end{tabular}
    \end{minipage}
    \hfill
    \begin{minipage}[t]{0.49\textwidth}
        \centering
        \textbf{\strut(c) Monocular depth estimation on NYUv2}
        \par\smallskip
    
        \begin{tabular}{@{}lccc@{}}
            \toprule
            Method & Params. & AbsRel$\downarrow$ & $\delta_1\uparrow$ \\
            \midrule
    
            \multicolumn{4}{c}{\textit{Open-source models}} \\
            \addlinespace[2pt]
    
            Depth Anything$^{\mathrm{F},\dagger}$\citep{yang2024depth}
            & $0.34\text{B}^{\mathrm{T}}$
            & 4.3 & 98.1 \\
    
            Depth Anything V2$^{\mathrm{F},\dagger}$\citep{yang2024depthv2}
            & $0.34\text{B}^{\mathrm{T}}$
            & 4.5 & 97.9 \\
    
            Metric3D$^{\mathrm{F},\ddagger}$\citep{yin2023metric3d}
            & $0.2\text{B}^{\mathrm{T}}$
            & 8.3 & 94.4 \\
    
            WorDepth$^{\mathrm{F},\ddagger}$\citep{zeng2024wordepth}
            & $0.3\text{B}^{\mathrm{T}}$
            & 8.8 & 93.9 \\
    
            DICEPTION$^{\mathrm{F},\S}$\citep{zhao2026diception}
            & $2\text{B}^{\mathrm{B}}$
            & 6.1 & 96.0 \\
    
            Lotus-2 (FLUX)$^{\mathrm{F},\dagger}$\citep{he2025lotus}
            & $17.59\text{B}^{\mathrm{T}}$
            & 4.1 & 97.6 \\
    
            Vision-Cheers$^{\mathrm{G},\dagger}$
            & $3\text{B}^{\mathrm{A}}$
            & 8.5 & 93.2 \\
    
            \addlinespace[3pt]
            \midrule
            \multicolumn{4}{c}{\textcolor{black!45}{\textit{Closed-source model}}} \\
            \addlinespace[2pt]
    
            \textcolor{black!45}{Vision Banana$^{\mathrm{G},\ddagger}$\citep{gabeur2026image}}
            & \textcolor{black!45}{--}
            & \textcolor{black!45}{8.1}
            & \textcolor{black!45}{94.8} \\
                
            \bottomrule
        \end{tabular}
        
        \par\smallskip
        {\raggedright\fontsize{6.5}{8}\selectfont
        
        $^\dagger$ GT-aligned disparity-space evaluation;
        $^\ddagger$ metric-depth evaluation;
        $^\S$ GT-aligned depth-space evaluation.
        
        \par}

    \end{minipage}
\end{table*}

\subsection{Vision-Cheers as a System-Level Instantiation}
\label{sec:system_instantiation}

Table~\ref{tab:main_results} evaluates the Vision-Cheers checkpoint after 48,196 Stage-1 and 1,000 Stage-2 steps, alongside task-focused perception models and generation and understanding systems. Appendix~\ref{app:final_training_data} documents its training data.

\subsubsection{Native Generation and Multimodal Understanding}
\label{sec:capability_retention}

Vision-Cheers achieves GenEval Overall 0.85 through the visual residual pathway. The same checkpoint scores 53.0 on MMStar, 37.8 on MMMU-Val, 88.6 on POPE, 75.5 on AI2D, 64.2 on OCRBench, and 79.1 on ChartQA (Table~\ref{tab:main_results}, panel a). Text-target understanding disables residual experts ($m_i=0$), so these benchmarks measure backbone capability after continued training. Appendix~\ref{app:full_capability_results} gives the benchmark breakdowns and published reference comparisons.

\subsubsection{Referring Segmentation and Monocular Depth}
\label{sec:gvp_results}

Vision-Cheers achieves 73.5/69.0 cIoU on RefCOCO and RefCOCOg, respectively. On monocular depth estimation, it obtains 8.5/93.2 AbsRel/$\delta_1$ on NYUv2, respectively (Table~\ref{tab:main_results}, panels b,c). These results show that a single checkpoint supports both segmentation and depth prediction through the same generative interface.

\subsection{Stage-1 Study: Effect of Routed Specialization}
\label{sec:stage1_ablation}
We compare direct continued fine-tuning with Stage-1 routed residual specialization from the same pretrained Cheers checkpoint under the controlled 1-M manifest setting described in Appendix~\ref{app:experiment_settings}. Both variants use identical data and training budgets, while Stage-1 additionally introduces sparsely routed residual experts. As shown in Table~\ref{tab:two_stage_ablation}, routed specialization improves RefCOCO validation performance from 46.5/46.3 to 56.7/57.0 cIoU/gIoU, demonstrating the benefit of route-specific residual transformations.

\begin{table*}[t]
\centering
\caption{
\textbf{Ablation studies of the two-stage framework under the controlled 1-M setting.}
Stage-1 studies routed specialization, while Stage-2 compares ownership strategies starting from the same Disjoint checkpoint.
}
\label{tab:two_stage_ablation}
\scriptsize

\begin{tabular}{lccccccc}
\toprule
Method & Stage-1 Steps & Stage-2 Steps & Logical Params & cIoU & gIoU & AbsRel & $\delta_1$ \\
\midrule

\multicolumn{8}{c}{\textbf{Stage 1: Routed specialization}}\\
\midrule
Direct FT 
& 1,953 & -- & -- & 46.5 & 46.3 & 12.1 & 86.7 \\
Disjoint checkpoint
& 1,953 & -- & 1.7B & 56.7 & 57.0 & 10.9 & 88.3 \\

\midrule

\multicolumn{8}{c}{\textbf{Stage 2: Ownership comparison}}\\
\midrule
Continued Disjoint
& 1,953 & 1,000 & 1.7B & 56.6 & 61.2 & 10.8 & 87.9 \\
Random MoP
& 1,953 & 1,000 & 1.4B & 38.7 & 38.4 & 10.7 & 88.5 \\
Fixed Partial
& 1,953 & 1,000 & 1.3B & 27.2 & 27.7 & 11.3 & 87.4 \\
MoP(Vision-Cheers)
& 1,953 & 1,000 & 1.4B & \textbf{62.2} & \textbf{63.3} & \textbf{10.3} & \textbf{88.9} \\

\bottomrule
\end{tabular}
\end{table*}

\subsection{Stage-2 Study: Controlled Ownership Comparison}
\label{sec:two_stage_ablation}

Table~\ref{tab:two_stage_ablation} compares MoP with continued disjoint training under the controlled 1-M continuation setting from a common Stage-1 Disjoint checkpoint. All continuation variants use identical data, optimization, trainable modules, DFHR, distillation, and evaluation settings. MoP and Random MoP additionally share grouping, response alignment, consolidation, down-projection treatment, binding, and sharing configuration, each retaining 1.414B residual parameters.
They differ in ownership assignment: MoP uses gate/up update compatibility and Random MoP randomizes the assignment. Appendices~\ref{app:method_details} and~\ref{app:full_ablation_results} give construction and training details.

\paragraph{Capacity-controlled comparison.}
Starting from the same disjoint checkpoint, MoP reduces residual parameters from 1.734B to 1.414B (18.5\% reduction), while improving RefCOCO cIoU/gIoU and NYUv2 depth metrics.
This parameter-controlled comparison suggests that the observed improvement is associated with the induced ownership structure rather than additional expert capacity.
\paragraph{Ownership selection.}
Random MoP performs substantially worse than compatibility-based MoP despite the same logical parameter budget, showing that the ownership assignment, rather than sharing alone, is important. MoP also outperforms output-similarity selection at the same residual budget (Table~\ref{tab:additional_controls}), supporting the downstream value of update compatibility.

\paragraph{Structural control.}
Fixed Partial shares all four groups per layer through a predetermined pair-sharing topology, retaining 1.349B residual parameters versus MoP's 1.414B with at most two shared groups per layer. Active residual width and recovery settings are identical. Appendix~\ref{app:alternative_configurations} specifies the topology, and Table~\ref{tab:capacity_results_full} gives optimization settings.

\paragraph{Additional controls.}
Table~\ref{tab:additional_controls} shows that MoP outperforms an MC-SMoE-inspired whole-expert merge at a similar residual budget, that two-stage training outperforms Direct MoP under matched topology, training steps, and sample exposure, and that $G=4$ outperforms $G=8$ in the tested comparison. Table~\ref{tab:seed_variability} reports calibration/recovery variability and the Random MoP three-seed summary.

\subsection{Cross-Architecture Validation on Bagel}
\label{sec:bagel_generalization}

To examine whether MoP relies on a specific UMM architecture, we apply the same primitive-level ownership mechanism to Bagel, another pretrained UMM, resulting in Vision-Bagel. We perform a matched 0.5M continuation experiment from a common Stage-1 disjoint specialization checkpoint, comparing continued disjoint training with MoP under identical data, optimization, and evaluation settings. The only difference is the ownership structure of residual experts: continued disjoint training preserves independent expert parameters, whereas MoP reorganizes expert ownership through primitive-level sharing.
Table~\ref{tab:bagel_mop} shows that MoP improves dense visual perception while reducing residual parameters on Bagel. This cross-architecture validation suggests that primitive-level ownership sharing is not specific to Cheers, but can be applied to different UMM backbones.
\begin{table}[t]
\centering
\caption{
\textbf{Cross-architecture validation of MoP on Bagel under the controlled 0.5M setting.}
Stage-1 disjoint specialization is trained for 1,400 steps, followed by 500-step continuation with either disjoint ownership or MoP from the same checkpoint.
}
\label{tab:bagel_mop}
\scriptsize
\begin{tabular}{lccccc}
\toprule
Method & Stage-1 Steps & Stage-2 Steps & Logical Residual Params & RefCOCO val (cIoU) & NYUv2 (AbsRel/$\delta_1$) \\
\midrule
Direct FT 
& 1,400 & -- & -- & 27.8 & 5.6/96.5 \\
Stage-1 Disjoint 
& 1,400 & -- & 1.7B & 34.9 & 6.0/96.2 \\
\midrule
Continued Disjoint 
& 1,400 & 500 & 1.7B & 33.8 & 5.5/96.8 \\
MoP(Vision-Bagel)
& 1,400 & 500 & 1.4B & 35.8 & 5.3/97.0 \\
\bottomrule
\end{tabular}
\end{table}

\begin{figure*}[t]
    \centering
    \includegraphics[width=\textwidth]{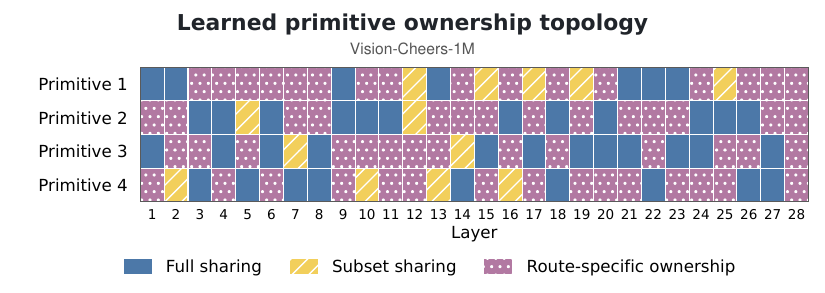}
    \caption{\textbf{Gate/up ownership in the Vision-Cheers-1M model.} Colors and patterns identify full, subset, or route-specific ownership, with at most two shared groups per layer. Indices are one-based, and primitive indices are local to each layer. Table~\ref{tab:app_topology_summary} reports aggregate statistics.}
    \label{fig:ownership_topology}
\end{figure*}

\subsection{Induced Ownership Topology}
\label{sec:operator_tests}

The offline-induced ownership topology of Vision-Cheers-1M contains 40 fully shared, 13 subset-shared, and 59 route-specific assignments across 28 layers and four groups per layer. The resulting topology satisfies the layer-wise sharing budget $b=2$, with shared and route-specific primitives coexisting rather than collapsing to either fully shared or fully independent experts.

These ownership assignments reduce logical gate/up copies from 336 expert-specific copies to 243 while keeping route-specific down projections. In the 1-M analysis model, residual parameters decrease from 1.734B to 1.414B (18.5\%), and whole-model unique parameters decrease by 7.4\%, with unchanged active residual parameters and nominal inference FLOPs. Detailed parameter accounting and topology statistics are provided in Appendix~\ref{app:controlled_parameter_counts} and Table~\ref{tab:app_topology_summary}.

Figure~\ref{fig:ownership_topology} visualizes the induced layer--group ownership structure. Importantly, this parameter reduction does not trade off perception quality: MoP achieves higher performance than the larger disjoint expert baseline (Section~\ref{sec:two_stage_ablation}), suggesting that the gains arise from the induced ownership structure rather than increased residual capacity.

\section{Conclusion}

We present Mixture of Primitives (MoP), a fine-grained expert-sharing mechanism that decouples routing identity from parameter ownership in sparse MoE models. 

Applied to unified multimodal models, MoP enables Cheers to support dense visual perception while maintaining generation and understanding capabilities. Controlled experiments and cross-architecture validation show that primitive-level ownership improves perception performance over disjoint experts while reducing residual parameters and preserving sparse execution.

\subsection*{AI use statement}

We used generative AI tools to assist with manuscript drafting and revision, language polishing, consistency checking, LaTeX preparation, and code assistance for visualization and analysis scripts. Generative AI was not used to fabricate or substitute experimental results, data, or citations. All AI-assisted text, code, figures, and analyses were reviewed by the authors; AI-assisted code was inspected and validated against the underlying experimental outputs, and manuscript claims and references were manually checked for correctness and consistency. We take full responsibility for the content of this work, including all text, claims, code, and artifacts produced with the aid of generative AI.

\subsection*{Ethics statement}

This work does not involve human-subject experiments or the collection of new personal data. Our experiments use established vision and multimodal benchmarks and are intended to study model architecture and parameter sharing for generative visual perception. We are not aware of additional ethical concerns specific to the proposed method.

\subsection*{Reproducibility statement}

Section~\ref{sec:method} specifies the MoP parameterization, topology selection, consolidation, recovery, and routing procedure. Section~\ref{sec:two_stage_ablation} and Appendices~\ref{app:training_objective} and~\ref{app:full_ablation_results} document the controlled comparisons, optimization settings, calibration procedure, and alternative configurations. Appendix~\ref{app:final_training_data} reports the final-model corpus and its contained targeted subset, and Appendix~\ref{app:final_training_procedure} reports the final-model stage settings separately from the controlled-study hyperparameters. Evaluation protocols, parameter accounting, and topology analysis appear in Appendices~\ref{app:task_protocols}, \ref{app:controlled_parameter_counts}, and~\ref{app:operator_analysis}.

The induced ownership structures used in our experiments are represented by explicit topology artifacts and calibration outputs. These artifacts, together with the alignment results and update-signature files, define the ownership assignments used during recovery. We provide these intermediate artifacts to enable verification and reuse of the reported topology. Reconstructing the exact topology from scratch additionally requires preserving the calibration samples and stochastic sampling states used during calibration.

\clearpage
\bibliography{references}
\bibliographystyle{plainnat}

\clearpage
\appendix

\section{Training Settings and Checkpoint Roles}
\label{app:experiment_settings}
Table~\ref{tab:experiment_settings} describes the large-scale system training. All Vision-Cheers system results in Table~\ref{tab:main_results} use the checkpoint after 48,196 Stage-1 specialization steps and 1,000 Stage-2 recovery steps.

\begin{table}[h]
    \centering
    \caption{Training settings and checkpoint roles. Data sizes describe corpus or manifest entries, not distinct images or optimization exposure. The Stage-2 pool is a subset of the Stage-1 corpus; The final Vision-Cheers checkpoint is trained on the full multimodal corpus, while the 1-M setting is used for controlled ablations under matched training conditions. Batch sizes are global, and continuation steps are per variant.}
    \label{tab:experiment_settings}
    \small
    \setlength{\tabcolsep}{3pt}
    \begin{tabular}{@{}p{0.21\linewidth}p{0.27\linewidth}rrp{0.22\linewidth}@{}}
        \toprule
        Setting / stage & Data pool & Steps & Batch & Role \\
        \midrule
        Final: Stage 1 & Approx.\ 38M corpus & 48,196 & 800 & Residual specialization \\
        Final: Stage 2 & 1,770,538-record subset & 1,000 & 800 & Final checkpoint \\
        \midrule
        1-M: specialization & 1,000,000-entry manifest & 1,953 & 512 & Common disjoint source \\
        1-M: continuation & Same 1-M manifest & 1,000 & 512 & MoP and matched controls \\
        \bottomrule
    \end{tabular}
\end{table}

\section{Dataset Composition and Provenance}
\label{app:dataset_provenance}
The final Vision-Cheers training corpus contains 38,268,990 JSONL training records. This count refers to record occurrences. The corpus consists of 28,268,990 main records and 10,000,000 replay entries inserted during stream construction.

The replay component reuses existing training records rather than introducing a separate annotation source. The final stream therefore contains repeated records by design. After exact normalized JSON-object deduplication, 22,098,946 unique records remain, while image-level deduplication is not performed because multiple records may correspond to different tasks, annotations, or instructions associated with the same image.

The final stream covers five task categories: understanding, generation, referring segmentation/grounding, instance segmentation, and depth estimation. The category distribution follows the intended 1:1:4:4:4 mixture ratio, with the replay stream preserving the same task proportions.

\section{Compute Infrastructure}
\label{app:compute_infrastructure}

All experiments are conducted on a cluster equipped with 400 MuXi Mars X203 AI accelerators. 
MuXi Mars X203 is a general-purpose AI accelerator designed for large-scale deep learning workloads, providing the computational resources used for training and evaluation in this work.
All experiments are performed using distributed training across multiple accelerators with mixed-precision computation.

\section{Detailed Method Equations}
\label{app:method_details}

\paragraph{Residual routing.}
Let $\bar E_{\ell,k}=E_{\ell,k}$ during specialization and $\bar E_{\ell,k}=E^\Phi_{\ell,k}$ after tying. At routed layer $\ell\in\mathcal L_r$, the token update is
\begin{equation}
    \Delta_i^\ell=m_i\bar E_{\ell,z_i^\ell}(h_i^\ell),\qquad
    \tilde{s}_i^\ell=s_i^\ell+F_\ell(h_i^\ell)+\Delta_i^\ell,
    \label{eq:conditional_factorization}
\end{equation}
where $h_i^\ell=\operatorname{RMSNorm}(s_i^\ell)$ and $m_i=1$ only for visual tokens. The layer-specific router is
\begin{equation}
    a_i^\ell=R_\ell(h_i^\ell),\qquad
    p_i^\ell=\operatorname{softmax}(a_i^\ell),\qquad
    z_i^\ell=\arg\max_{k\in[K]}p_{i,k}^\ell.
    \label{eq:router}
\end{equation}
The one-hot vector used by DFHR is $q_{i,k}^\ell=\mathbf 1[k=z_i^\ell]$.

\paragraph{Residual primitives and alignment.}
A specialized expert and its untied primitive $g$ are
\begin{equation}
    E_{\ell,k}(h)=W^{\ell,k}_{\mathrm{down}}
    \left[\operatorname{SiLU}\!\left(W^{\ell,k}_{\mathrm{gate}}h\right)
    \odot W^{\ell,k}_{\mathrm{up}}h\right],
    \label{eq:residual_operator}
\end{equation}
\begin{equation}
    P_{\ell,g,k}(h)=W^{\ell,g,k}_{\mathrm{down}}
    \left[\operatorname{SiLU}\!\left(W^{\ell,g,k}_{\mathrm{gate}}h\right)
    \odot W^{\ell,g,k}_{\mathrm{up}}h\right],
    \label{eq:primitive_group}
\end{equation}
Here $\odot$ is elementwise multiplication. For hidden width $d$, the full gate/up matrices lie in $\mathbb R^{d_{\mathrm{op}}\times d}$ and the down matrix in $\mathbb R^{d\times d_{\mathrm{op}}}$. We use equal-width groups with $d_g=d_{\mathrm{op}}/G$, so every group permutation preserves parameter shape. Let $\mathfrak S_G$ be the permutations of $[G]$, set $\pi_{\ell,1}=\mathrm{id}$ for the reference expert, and let $\mathcal I_{\mathrm{cal}}$ index calibration token states. For $k\in\{2,\ldots,K\}$, response alignment solves
\begin{equation}
    \pi_{\ell,k}^{*}
    =\arg\max_{\pi\in\mathfrak S_G}
    \sum_{g=1}^{G}\mathbb E_{i\in\mathcal I_{\mathrm{cal}}}
    \left[\cos\!\left(P_{\ell,g,1}(h_i^\ell),P_{\ell,\pi(g),k}(h_i^\ell)\right)\right].
    \label{eq:group_alignment}
\end{equation}
The permutation acts on complete group blocks, synchronizing gate/up rows and down columns without changing the expert function or the ordering within a block. Gate/up averaging and gradient comparison use these retained within-group coordinates. The response score establishes group-level candidates without aligning individual neurons within each group. After alignment, gate/up update compatibility is
\begin{equation}
    C^{\mathrm{upd}}_{\ell,g}(k,k')=\left\langle\upsilon_{\ell,g,k},\upsilon_{\ell,g,k'}\right\rangle.
    \label{eq:gradient_compatibility}
\end{equation}
Equation~\ref{eq:gradient_signature} differentiates a linearized residual-response objective with respect to gate/up parameters, holding calibration states, upstream gradients, and down weights fixed. The accumulated gate/up gradients are concatenated and normalized. Their inner product measures local directional agreement over the calibration mixture, rather than the finite response change from averaging weights. This compatibility supplies the ownership selector.

\paragraph{Partition induction.}
\label{app:partition_selector}
The reported selector hyperparameters are $\tau_{\mathrm{full}}=-0.02$, $\tau_{\mathrm{pair}}=0.02$, and $b=2$. The thresholds serve different partition tests: full sharing tests all three pairwise relations against the permitted compatibility range, while pair sharing requires positive agreement for the selected pair. They specify the reported configuration, rather than an optimized parameter-reduction target.

For each routed layer, apply the following procedure:
\begin{enumerate}
    \item Traverse groups in the order stored with their calibration signatures. Read $c_{12},c_{13},c_{23}$ from gate/up update compatibility.
    \item Compute $f_g=\min(c_{12},c_{13},c_{23})$. If $f_g\geq\tau_{\mathrm{full}}$, assign the full candidate $123$ and skip the pair test.
    \item Otherwise, compute $p_g=\max(c_{12},c_{13},c_{23})$. If $p_g\geq\tau_{\mathrm{pair}}$, assign the maximizing pair with the third route specific. Equal pair scores select the first pair in $(1,2),(1,3),(2,3)$ order.
    \item If neither test passes, assign $1|2|3$.
    \item For every non-specific candidate, compute $S_{\ell,g}(\widehat\phi_{\ell,g})$ from Equation~\ref{eq:partition_score}.
    \item Stably sort these candidates by decreasing $S$. Equal scores preserve group traversal order.
    \item Retain the first $\min(b,N_{\mathrm{eligible}})$ candidates with their assigned partitions, where $N_{\mathrm{eligible}}$ is the number of non-specific candidates in that layer.
    \item Set all other groups to $1|2|3$ and keep the resulting topology fixed during recovery.
\end{enumerate}

The layerwise structural sharing constraint is
\begin{equation}
    \sum_{g=1}^{G}\mathbf 1[|\phi_{\ell,g}|<K]\leq b,
    \qquad \ell\in\mathcal L_r.
    \label{eq:sharing_budget}
\end{equation}
Full and pair candidates each consume one shared-group slot, not an equal number of parameters. Their different gate/up copy counts enter Equation~\ref{eq:residual_parameter_counts} after topology induction. With $G=4$ and $b=2$, every route retains at least two specific groups.

\paragraph{Random ownership selection.}
\label{app:random_ownership}
Random MoP samples ownership assignments using three topology seeds under the matched construction, sharing configuration, and recovery settings in Section~\ref{sec:two_stage_ablation}. It preserves the counts of the learned sharing patterns while randomizing their binding assignments. Each sampled topology undergoes recovery and evaluation, and the reported task scores are arithmetic means across the three runs. MoP uses the gate/up update signatures in Equation~\ref{eq:gradient_signature}; both variants retain 1.414B residual parameters (Table~\ref{tab:capacity_results_full}).

\paragraph{Recovery and routing controls.}
Let $\mathcal V_\ell=\{i:m_i=1\}$ be the visual token indices at layer $\ell$ in the current minibatch and $\mathcal L_+=\{\ell\in\mathcal L_r:|\mathcal V_\ell|>0\}$. Frozen teacher experts $E^T_{\ell,k}$ are loaded from the Stage-1 specialization checkpoint as buffers. They use the student's normalized states $h_i^\ell$ and selected expert identities $z_i^\ell$. No teacher backbone or router is evaluated. The local distillation loss is
\begin{equation}
    \mathcal L_{\mathrm{dist}}
    =\frac{1}{|\mathcal L_+|}\sum_{\ell\in\mathcal L_+}
    \frac{1}{|\mathcal V_\ell|}\sum_{i\in\mathcal V_\ell}
    \left\|E^\Phi_{\ell,z_i^\ell}(h_i^\ell)
    -\operatorname{sg}\!\left(E^T_{\ell,z_i^\ell}(h_i^\ell)\right)\right\|_2^2.
    \label{eq:primitive_distillation}
\end{equation}
Squared errors are summed over hidden dimensions, averaged over visual tokens, and then averaged over eligible layers. The loss is zero if $\mathcal L_+$ is empty; its coefficient is applied once in Equation~\ref{eq:total_loss}. Let $\bar e_i^\ell=\sum_jp_{i,j}^\ell e_{i,j}^\ell$. Differentiating the DFHR gate through the softmax gives
\begin{equation}
    \frac{\partial\mathcal L_{\mathrm{task}}}{\partial a_{i,k}^\ell}
    =m_i p_{i,k}^\ell
    \left\langle r_i^\ell,e_{i,k}^\ell-\bar e_i^\ell\right\rangle.
    \label{eq:dense_router_gradient}
\end{equation}
The selected-feedback control uses
\begin{equation}
    \Delta_{i,\mathrm{sel}}^\ell
    =m_i\left[1+p_{i,z_i^\ell}^\ell
    -\operatorname{sg}(p_{i,z_i^\ell}^\ell)\right]e_{i,z_i^\ell}^\ell.
    \label{eq:selected_feedback}
\end{equation}
Unlike selected feedback, Hard MoE uses the unweighted output $\Delta_i^\ell=m_i e_{i,z_i^\ell}^\ell$ without a straight-through gate. Its router receives auxiliary and z-loss gradients but no task-loss gradient through the discrete choice. Both variants execute only the selected expert. Soft MoE uses $\Delta_i^\ell=m_i\sum_k p_{i,k}^\ell e_{i,k}^\ell$ and evaluates all three experts during training; task-loss gradients reach the router and all experts. Dense-feedback Top-1 instead evaluates all candidates for the router surrogate while updating only selected-path expert parameters.

\paragraph{Residual expert initialization and alignment.}
\label{app:residual_initialization}.
Residual experts are instantiated as independent SwiGLU modules before Stage-1 specialization. 
The gate and up projections are independently initialized from $\mathcal{N}(0,0.02^2)$, while the residual down projections are initialized to zero, making each residual branch function-preserving at initialization. 
The experts therefore share the same dimensional organization and primitive indexing convention, but do not inherit a common pretrained parameter basis. 
Stage-1 disjoint specialization allows the route-specific parameters to evolve independently while preserving the within-group coordinate convention.

After specialization, group-level Hungarian alignment jointly permutes gate/up row blocks and down column blocks without changing the ordering within each primitive group. 
Subsequent elementwise gate/up averaging is performed on these aligned within-group coordinates. 
Router weights are initialized with standard deviation $10^{-3}$, and loading the Stage-1 specialization checkpoint for MoP construction preserves the trained residual parameters rather than reinitializing them.

\paragraph{Consolidation and recovery ownership.}
Let $W^{A,a}_{\ell,g,k}$ denote aligned weights from the Stage-1 specialization checkpoint for $a\in\{\mathrm{gate},\mathrm{up}\}$, and let $W^{A,\mathrm{down}}_{\ell,g,k}$ be the corresponding aligned down projection. For initialization block $B^\Psi_{\ell,g}(k)$, consolidation applies
\begin{equation}
    \widetilde W^{a}_{\ell,g,k}
    =\frac{1}{|B^\Psi_{\ell,g}(k)|}
    \sum_{j\in B^\Psi_{\ell,g}(k)}W^{A,a}_{\ell,g,j},
    \qquad a\in\{\mathrm{gate},\mathrm{up}\}.
    \label{eq:offline_initialization}
\end{equation}
The down projection is copied separately as $\widetilde W^{\mathrm{down}}_{\ell,g,k}=W^{A,\mathrm{down}}_{\ell,g,k}$, without averaging across experts. Rebinding averages the loaded gate/up copies within each recovery block $B\in\phi_{\ell,g}$ and makes its routes reference the same gate/up parameter objects. Aligned down projections remain separate, independently trainable parameter objects throughout recovery.

Here $\Psi$ denotes initialization/consolidation blocks and $\Phi$ denotes recovery parameter ownership. MoP and Random MoP use the same mapping from an assignment to these partitions and the same averaging, binding, and recovery operations. Fixed Partial applies these operators to its predetermined assignment.

\paragraph{Serialization.}
Table~\ref{tab:layer_group_topology} lists the 112 recovery assignments in $\Phi$. Each tied gate/up object accumulates gradients from tokens routed to any expert in its block, while down projections adapt independently. The native distributed checkpoint preserves shared modules. HF export materializes expert tensors; reloading for shared execution uses the saved recovery topology to restore gate/up ownership.

\section{Training Objectives and Router Regularization}
\label{app:training_objective}

Let $c$ denote the interleaved multimodal context and $\Theta$ all trainable model parameters. For text target $w_{1:M}$, Cheers uses
\begin{equation}
    \mathcal{L}_{\mathrm{text}}
    =-\frac{1}{M}\sum_{j=1}^{M}\log \Pr_\Theta(w_j\mid w_{<j},c).
    \label{eq:text_loss}
\end{equation}
Let $x_1\sim p_{\mathrm{enc}}$ be the encoded visual target, $x_0\sim\mathcal{N}(0,I)$ noise, and $\tau\sim\mathcal{U}(0,1)$ flow time. Define $x_\tau=\tau x_1+(1-\tau)x_0$ and target velocity $d_\tau=x_1-x_0$. The predictor $v_\Theta(x_\tau,\tau,c)$ outputs a velocity in the latent space, and the visual loss is
\begin{equation}
    \mathcal{L}_{\mathrm{vis}}
    =\mathbb{E}_{x_0,x_1,\tau}
    \left[\left\|v_\Theta(x_\tau,\tau,c)-d_\tau\right\|_2^2\right].
    \label{eq:visual_loss}
\end{equation}
The target modality selects
\begin{equation}
    \mathcal{L}_{\mathrm{task}}
    =\begin{cases}
        \lambda_{\mathrm{text}}\mathcal{L}_{\mathrm{text}}, & \text{text token},\\
        \lambda_{\mathrm{vis}}\mathcal{L}_{\mathrm{vis}}, & \text{visual token}.
    \end{cases}
    \label{eq:task_loss}
\end{equation}
At fixed layer $\ell$, let $\mathcal I_r^\ell=\{i:m_i=1\}$ be the routed visual tokens and $N_r=|\mathcal I_r^\ell|$. Suppressing superscript $\ell$, define $f_k=N_r^{-1}\sum_{i\in\mathcal I_r^\ell}\mathbf{1}[z_i=k]$ and $\bar p_k=N_r^{-1}\sum_{i\in\mathcal I_r^\ell}p_{i,k}$. We use
\begin{equation}
    \mathcal{L}_{\mathrm{bal}}=K\sum_{k=1}^{K}f_k\bar p_k,
    \qquad
    \mathcal{L}_{z}=\frac{1}{N_r}\sum_{i\in\mathcal I_r^\ell}
    \left(\log\sum_{k=1}^{K}\exp(a_{i,k})\right)^2.
    \label{eq:router_regularizers}
\end{equation}
When $N_r=0$, we set $\mathcal L_{\mathrm{bal}}=\mathcal L_z=0$. The complete objective is
\begin{equation}
    \mathcal L=\mathcal L_{\mathrm{task}}
    +\lambda_{\mathrm{bal}}\mathcal L_{\mathrm{bal}}
    +\lambda_z\mathcal L_z
    +\lambda_{\mathrm{dist}}\mathcal L_{\mathrm{dist}},
    \label{eq:total_loss}
\end{equation}
The controlled and supplementary runs use $\lambda_{\mathrm{text}}=\lambda_{\mathrm{vis}}=1$ and average router losses across routed layers. Router auxiliary and z-loss coefficients are $10^{-3}$ and $10^{-4}$, respectively. 
Disjoint specialization uses \(\lambda_{\mathrm{dist}}=0\). Continued disjoint training, Random MoP, and MoP use \(\lambda_{\mathrm{dist}}=1\) with the same frozen specialization experts evaluated on each student's states and routes. Fixed Partial uses the same local residual-distillation settings, objective, and coefficient as MoP. For continued disjoint training, Equation~\ref{eq:primitive_distillation} uses the all-specific partition. The distillation term sums hidden-coordinate errors before token and layer averaging.

\paragraph{Ablation optimization.}
All ablation runs use AdamW with $\beta_1=0.9$, $\beta_2=0.95$, $\epsilon_{\mathrm{opt}}=10^{-8}$, zero weight decay, gradient-norm clipping at 1.0, and BF16 with FSDP/HSDP. The learning rate is constant after a 2\% warmup; continuation-run expert and router parameter groups have no warmup. Pretrained parameters use a 0.1 learning-rate multiplier and routers use 1.0. Disjoint specialization uses base rate \(1.5\times10^{-4}\) and expert multiplier 1.0. Continued disjoint training, Random MoP, Fixed Partial, and MoP use base rate \(3\times10^{-5}\) and expert multiplier 0.2, with identical optimization schedules and trainable modules. With per-rank microbatch size 1, specialization uses 256 ranks and accumulation 2, while completed continuation runs use 128 ranks and accumulation 4, giving effective batch size 512. The trainable set includes the language model and residual modules, token embeddings/LM head, multimodal projectors, vision-representation module, and time embedding.

\paragraph{Ablation mixture and split scope.}
The ablation training manifest contains 1,000,000 entries with 606,981 distinct record IDs, separate from the final-model approximately 38M multimodal corpus and its contained 1,770,538-record targeted subset (Appendix~\ref{app:final_training_data}). The remaining 393,019 occurrences repeat an ID; entries therefore do not represent one million unique examples. Source metadata include COCO-derived depth and instance data, COCONut, VIPSeg, Flickr, Hypersim, LVIS, and RefCOCO. Training uses the training split of each source, and segmentation evaluation uses the standard validation splits. The ablation training mixture contains no images from the validation sets used for evaluation, including across source tasks. Referring validation reference IDs, annotations, and image--expression pairs are also disjoint from their corresponding training sources.

\paragraph{Ablation calibration sampling.}
For response alignment, we selected 256 calibration entries from the ablation manifest, of which 195 completed forward passes. For update-signature extraction, we selected 128 entries from the same manifest, of which 109 completed backpropagation of the image loss and entered signature accumulation.The source-stratified sampler uses seed 42 and metadata fields or ID prefixes to define 20 source buckets. Reservoir sampling retains up to 64 entries per bucket before shuffling the combined candidate pool; allocation is not equal across the three downstream tasks. Alignment uses at most the first 8,192 concatenated visual-target states per layer and Hungarian matching of tokenwise response cosines. Signature extraction uses at most 8,192 visual-target states per sample and layer, randomly subsampling longer sequences. It accumulates only gate and up gradient blocks from the image-loss upstream gradient, concatenates them, and normalizes each expert/group signature after accumulation. Down projections enter the primitive response but are held fixed for signature extraction.

\section{Complete Capability Comparisons}
\label{app:full_capability_results}

Table~\ref{tab:geneval_results_full} extends the generation comparison in Table~\ref{tab:main_results}(c) with additional models and component categories. Table~\ref{tab:understanding_results_full} reports the six understanding results from Table~\ref{tab:main_results}(d), alongside additional benchmark columns and reference models. Cheers (reported) reproduces published values.

\begin{table*}[t]
    \centering
    \caption{Extended generation comparison and GenEval category breakdown for the final checkpoint in Table~\ref{tab:main_results}. Reference scores follow \citet{zhang2026cheers}.}
    \label{tab:geneval_results_full}
    \scriptsize
    \setlength{\tabcolsep}{4.5pt}
    \begin{tabular}{lcccccccc}
        \toprule
        Model & $P_{\mathrm{active}}$ & Single Obj. & Two Obj. & Counting & Colors & Position & Color Attr. & Overall \\
        \midrule
        LlamaGen & 0.8B & 0.71 & 0.34 & 0.21 & 0.58 & 0.07 & 0.04 & 0.32 \\
        SDXL & 2.6B & 0.98 & 0.74 & 0.39 & 0.85 & 0.15 & 0.23 & 0.55 \\
        DALL-E 3 & N/R & 0.96 & 0.87 & 0.47 & 0.83 & 0.43 & 0.45 & 0.67 \\
        SD3-Medium & 2B & 0.99 & 0.94 & 0.72 & 0.89 & 0.33 & 0.60 & 0.74 \\
        Chameleon & 7B & -- & -- & -- & -- & -- & -- & 0.39 \\
        Show-o & 1.3B & 0.95 & 0.52 & 0.49 & 0.82 & 0.11 & 0.28 & 0.53 \\
        TokenFlow-XL & 14B & 0.95 & 0.60 & 0.41 & 0.81 & 0.16 & 0.24 & 0.55 \\
        Janus & 1.3B & 0.97 & 0.68 & 0.30 & 0.84 & 0.46 & 0.42 & 0.61 \\
        JanusFlow & 1.3B & -- & -- & -- & -- & -- & -- & 0.63 \\
        Transfusion & 7.3B & -- & -- & -- & -- & -- & -- & 0.63 \\
        D-DiT & 2B & 0.97 & 0.80 & 0.54 & 0.76 & 0.32 & 0.50 & 0.65 \\
        Emu3 & 8B & 0.99 & 0.81 & 0.42 & 0.80 & 0.49 & 0.45 & 0.66 \\
        Janus-Pro & 1.5B & 0.98 & 0.82 & 0.51 & 0.89 & 0.65 & 0.56 & 0.73 \\
        Show-o2 & 1.5B & 0.99 & 0.86 & 0.55 & 0.86 & 0.46 & 0.63 & 0.73 \\
        Harmon & 1.5B & 0.99 & 0.86 & 0.66 & 0.85 & 0.74 & 0.48 & 0.76 \\
        Tar & 1.5B & 0.99 & 0.91 & 0.76 & 0.81 & 0.57 & 0.51 & 0.76 \\
        Cheer & 1.5B & 0.98 & 0.92 & 0.65 & 0.86 & 0.63 & 0.65 & 0.78 \\
        \midrule
        \textbf{Vision-Cheers} & 3B & 0.98 & 0.93 & 0.73 & 0.90 & 0.85 & 0.73 & 0.85 \\
        \bottomrule
    \end{tabular}
\end{table*}

\begin{table*}[t]
    \centering
    \caption{Extended multimodal-understanding comparison for the final checkpoint in Table~\ref{tab:main_results}. Vision-Cheers reports MMMU-Val; its OCRBench and ChartQA columns correspond to OCR and Chart in panel (d). Residual experts are disabled for text targets. Reference scores follow \citet{zhang2026cheers}. Dashes denote unreported reference scores.}
    \label{tab:understanding_results_full}
    \scriptsize
    \setlength{\tabcolsep}{2.6pt}
    \resizebox{\textwidth}{!}{%
    \begin{tabular}{lccccccccccc}
        \toprule
        Model & $P_{\mathrm{active}}$ & SEEDBench & MMStar & MMBench & ChartQA & OCRBench & RealWorldQA & POPE & AI2D & MathVista & MMMU \\
        \midrule
        MobileVLM-V2 & 1.4B & -- & -- & 57.7 & -- & -- & -- & 84.3 & -- & -- & -- \\
        Qwen2-VL & 2B & -- & 48.0 & 72.2 & 73.5 & 80.9 & 62.9 & -- & 74.7 & 43.0 & 41.1 \\
        DeepSeek-VL & 7B & 70.4 & -- & 73.2 & -- & 45.6 & -- & 88.1 & -- & 36.1 & 36.6 \\
        mPLUG-Owl2 & 7B & 57.8 & -- & 64.5 & 22.8 & 25.5 & 50.3 & 86.2 & 55.7 & -- & 32.7 \\
        Emu3 & 8B & 68.2 & -- & 58.5 & 68.6 & 68.7 & 57.4 & 85.2 & 70.0 & -- & 31.6 \\
        Show-o & 1.3B & 51.5 & -- & -- & -- & -- & -- & 80.0 & -- & -- & 26.7 \\
        Show-o2 & 1.5B & 65.6 & 43.4 & 67.4 & 40.0 & 24.5 & 56.5 & -- & 69.0 & -- & 37.1 \\
        JanusFlow & 1.3B & 70.5 & 40.6 & 74.9 & 64.6 & 53.2 & 41.2 & 88.0 & 54.2 & -- & 29.3 \\
        Janus-Pro & 1.5B & 68.3 & 43.1 & 75.5 & 23.4 & 48.7 & 52.6 & 86.2 & 64.5 & -- & 36.3 \\
        Harmon & 1.5B & 67.1 & 35.3 & 65.5 & 29.8 & 11.2 & 49.8 & 87.6 & 57.0 & -- & 38.9 \\
        Tar & 1.5B & 70.4 & -- & 65.6 & -- & -- & -- & 88.4 & -- & -- & 36.0 \\
        Cheers (reported) & 1.5B & 71.7 & 50.9 & 70.4 & 75.7 & 58.4 & 60.9 & 87.9 & 74.4 & 50.5 & 36.0 \\
        \midrule
        \textbf{Vision-Cheers} & 3B & 72.2 & 53.0 & 71.6 & 79.1 & 64.2 & 59.1 & 88.6 & 75.5 & -- & 37.8 \\
        \bottomrule
    \end{tabular}%
    }
\end{table*}

\section{Supplementary Ablations and Analysis}
\label{app:full_ablation_results}

All results in this section use the 1-M setting. Results labeled MoP are obtained with the Vision-Cheers-1M analysis model from Table~\ref{tab:two_stage_ablation}.

\subsection{Training Configurations}
Table~\ref{tab:capacity_results_full} gives optimization settings and logical residual parameter counts for the continuation variants in Section~\ref{sec:two_stage_ablation}. Appendix~\ref{app:method_details} specifies construction operators, and Appendix~\ref{app:training_objective} gives the data, teacher, and training protocol.

\begin{table*}[t]
    \centering
    \caption{Optimization settings and reported logical residual counts for 1-M continuation. Each run uses 1,000 steps, batch size 512, DFHR, pretrained/router learning-rate multipliers 0.1/1.0, and 0.578B active residual parameters. Random MoP uses three seeds for topology sampling. Training and calibration seed settings are given in Appendix~\ref{app:training_objective}. Reductions are relative to 1.734B disjoint ownership; counts are rounded.}
    \label{tab:capacity_results_full}
    \small
    \setlength{\tabcolsep}{4pt}
    \begin{tabular}{lrrrrr}
        \toprule
        Method & Base LR & Expert mult. & $\lambda_{\mathrm{dist}}$ & $P_{\mathrm{total}}^{\mathrm{res}}$ & Reduction \\
        \midrule
        Continued disjoint & $3\times10^{-5}$ & 0.2 & 1 & 1.734B & 0.0\% \\
        Random MoP & $3\times10^{-5}$ & 0.2 & 1 & 1.414B & 18.5\% \\
        Fixed Partial & $3\times10^{-5}$ & 0.2 & 1 &1.349B & 22.2\%\\
        MoP & $3\times10^{-5}$ & 0.2 & 1 & 1.414B & 18.5\% \\
        \bottomrule
    \end{tabular}
\end{table*}

\subsection{Ownership-Strategy and Structural Controls}
\label{app:alternative_configurations}
Table~\ref{tab:alternative_configuration_results} collects the MoP, Random MoP, and Fixed Partial results from the common continuation setting. The variants differ in their sharing assignments and use the construction operators in Appendix~\ref{app:method_details}. Fixed Partial's predetermined topology is specified below.

\subsection{Primitive Alignment Analysis}
Fixed Partial uses a predetermined topology repeated across all 28 routed layers. With the paper's one-based group and expert indices, groups $g=1,2,3,4$ use $12|3$, $13|2$, $23|1$, and $12|3$, respectively. These correspond to the zero-based patterns $01|2$, $02|1$, $12|0$, and $01|2$. All 112 layer-group assignments use pairwise sharing: 56 groups share experts 1--2, 28 share experts 1--3, and 28 share experts 2--3. There are zero fully shared groups and zero route-specific groups. Fixed Partial sets these assignments directly rather than using compatibility-based heterogeneous topology selection.

Fixed Partial applies the same averaging and tying rules with its predetermined $\Psi=\Phi$. This structural control retains 1.349B residual parameters at the same active residual width and recovery settings as MoP and Random MoP.

\begin{table*}[t]
    \centering
    \caption{Ownership selection and fixed pair-sharing on the 1-M mixture. MoP and Random MoP use the matched protocol in Section~\ref{sec:two_stage_ablation}; Random MoP scores are means over three topology seeds. Fixed Partial shares their active residual width and recovery settings, with logical parameter counts given in Table~\ref{tab:capacity_results_full}. Metrics are percentages on RefCOCO val and NYUv2 depth estimation.}
    \label{tab:alternative_configuration_results}
    \label{tab:fixed_partial_results}
    \small
    \begin{tabular}{lrrrrr}
        \toprule
        & \multicolumn{2}{c}{RefCOCO val} & \multicolumn{2}{c}{NYUv2} \\
        Method & cIoU$\uparrow$ & gIoU$\uparrow$  & AbsRel$\downarrow$ & $\delta_1\uparrow$ \\
        \midrule
        Random MoP & 38.682 & 38.397 & 10.70 & 88.50 \\
        Fixed Partial & 27.215 & 27.675& 11.33 & 87.44 \\
        MoP & 62.158 & 63.347 & 10.29 & 88.85 \\
        \bottomrule
    \end{tabular}
\end{table*}

MoP exceeds Random MoP by 23.476 cIoU and 24.950 gIoU. On NYUv2, MoP reduces AbsRel from 10.70 to 10.29 and raises $\delta_1$ from 88.50 to 88.85. Fixed Partial provides the complementary predetermined pair-sharing structural control. Random MoP's three-seed mean and standard deviation are reported in Table~\ref{tab:seed_variability}.

\subsection{Additional Sharing, Training, and Granularity Controls}
\label{app:additional_controls}

Table~\ref{tab:additional_controls} organizes the additional 1-M comparisons into sharing strategy, training strategy, and group granularity.

\begin{table*}[t]
    \centering
    \caption{Additional controls in the 1-M setting. Bold row labels identify the same default MoP configuration in all three blocks: gradient-based topology, two-stage training, and $G=4$. Counts are unique residual parameters in billions, rounded as shown; metrics are percentages. Direct MoP matches the default topology, total optimization steps, and sample exposure.}
    \label{tab:additional_controls}
    \begingroup
    \small
    \setlength{\tabcolsep}{5pt}
    \begin{tabular}{lrrrrr}
        \toprule
        & & \multicolumn{2}{c}{RefCOCO val} & \multicolumn{2}{c}{NYUv2} \\
        \cmidrule(lr){3-4}\cmidrule(lr){5-6}
        \multicolumn{6}{l}{\textbf{(a) Sharing strategy}} \\
        Method & \shortstack{Residual\\params (B)} & cIoU$\uparrow$ & gIoU$\uparrow$ & AbsRel$\downarrow$ & $\delta_1\uparrow$ \\
        \midrule
        Expert-level params sharing & 1.404 & 58.0 & 59.3 & 11.5 & 86.8 \\
        MoP (output-based topology) & 1.414 & 55.5 & 57.7 & 11.3 & 87.5 \\
        \textbf{MoP (gradient-based topology)} & 1.414 & 62.2 & 63.3 & 10.3 & 88.9 \\
        \midrule
        \multicolumn{6}{l}{\textbf{(b) Training strategy}} \\
        Method & \shortstack{Residual\\params (B)} & cIoU$\uparrow$ & gIoU$\uparrow$ & AbsRel$\downarrow$ & $\delta_1\uparrow$ \\
        \midrule
        Direct MoP & 1.4 & 58.8 & 61.5 & 10.5 & 88.7 \\
        \textbf{Two-stage MoP} & 1.4 & 62.2 & 63.3 & 10.3 & 88.9 \\
        \midrule
        \multicolumn{6}{l}{\textbf{(c) Group granularity}} \\
        $G$ & \shortstack{Residual\\params (B)} & cIoU$\uparrow$ & gIoU$\uparrow$ & AbsRel$\downarrow$ & $\delta_1\uparrow$ \\
        \midrule
        1 & 1.1 & 59.1& 61.2 & 10.5 & 88.7 \\
        \textbf{4} & 1.4 & 62.2 & 63.3 & 10.3 & 88.9 \\
        8 & 1.4 & 57.0 & 57.8 & 11.3 & 86.9 \\
        \bottomrule
    \end{tabular}
    \endgroup
\end{table*}

In block (a), output-based MoP selects ownership using output similarity at the same residual parameter budget as gradient-based MoP. The MC-SMoE-inspired expert-level baseline applies group-level response alignment, then uses full-expert output similarity on common calibration tokens to select 16 of the 28 layers. At each selected layer, it averages and shares the gate/up/down parameters of the most similar expert pair while retaining all three routing identities. Unlike MoP, it also shares down projections, so this comparison does not isolate sharing granularity.

In block (b), Direct MoP trains a fixed sharing topology from initialization. The topology is precomputed from the two-stage model's Stage-1 checkpoint; the matched training budget excludes the separate computation used to obtain it. In block (c), $G=8$ uses 560 channels per group, versus 1,120 for $G=4$.

\subsection{Calibration and Recovery Variability}
\label{app:mop_variability}

Table~\ref{tab:seed_variability} reports MoP calibration/recovery repeats and the Random MoP three-seed summary. MoP uses seeds 42, 43, and 44 from the same Stage-1 checkpoint, resampling calibration data, inducing the topology, and completing recovery under fixed selection, training-budget, and evaluation settings. These repeats measure calibration/recovery variability with Stage~1 held fixed; Random MoP instead varies topology seeds.

\begin{table*}[t]
    \centering
    \caption{Three-run variability in the 1-M setting. MoP rows list paired calibration/recovery seeds. Summary rows report mean $\pm$ standard deviation; MoP uses the sample standard deviation. Random MoP reports the aggregate over three topology-seed runs. All metrics are percentages.}
    \label{tab:seed_variability}
    \begingroup
    \small
    \setlength{\tabcolsep}{6pt}
    \begin{tabular}{lrrrr}
        \toprule
        & \multicolumn{2}{c}{RefCOCO val} & \multicolumn{2}{c}{NYUv2} \\
        Run / summary & cIoU$\uparrow$ & gIoU$\uparrow$ & AbsRel$\downarrow$ & $\delta_1\uparrow$ \\
        \midrule
        \multicolumn{5}{l}{MoP: calibration/recovery seeds} \\
        42/42 & 62.2 & 63.3 & 10.3 & 88.9 \\
        43/43 & 61.0 & 62.3 & 10.2 & 89.9 \\
        44/44 & 61.2 & 62.6 & 10.4 & 89.3 \\
        MoP (mean $\pm$ SD) & $61.47\pm0.64$ & $62.73\pm0.51$ & $10.30\pm0.10$ & $89.37\pm0.50$ \\
        \midrule
        Random MoP (mean $\pm$ SD) & $38.7\pm1.1$ & $38.4\pm0.8$ & $10.7\pm0.2$ & $88.5\pm0.1$ \\
        \bottomrule
    \end{tabular}
    \endgroup
\end{table*}

\subsection{Alignment Statistics}

To verify that Hungarian matching performs non-trivial primitive correspondence estimation rather than simply preserving the original group ordering, we analyze the alignment assignments used in MoP construction. Across 28 transformer layers and two non-reference experts per layer, Hungarian matching produces 55 out of 56 non-identity expert-to-reference assignments. At the primitive level, 175 out of 224 group correspondences are mapped to different reference-group indices. These results indicate that primitive correspondence after expert specialization generally differs from the original channel-group ordering, motivating explicit alignment before parameter sharing.

We emphasize that this analysis characterizes the structural effect of alignment, i.e., whether Hungarian matching changes primitive correspondence. It does not isolate the individual contribution of alignment to downstream performance, which would require a dedicated no-alignment ablation.

\subsection{MoP Calibration Procedure}
\label{app:calibration}

The MoP topology induction uses calibration data sampled from the same mixed multimodal training pool used for Stage-1 specialization. 
Calibration examples are sampled using a fixed seed and bucketed reservoir sampling based on task metadata.

\begin{table}[h]
\centering
\caption{Calibration statistics for MoP construction.}
\begin{tabular}{lccc}
\toprule
Stage & Selected samples & Valid samples & Purpose \\
\midrule
Response alignment & 256 & 195 & Hungarian matching \\
Update signature extraction & 128 & 109 & Ownership induction \\
\bottomrule
\end{tabular}
\end{table}

The calibration loader uses seed 42 and performs bucketed sampling according to task and dataset metadata. 
The sampled examples are drawn from the 1M mixed training pool rather than validation benchmarks.

For alignment, routed visual responses are collected and used to compute primitive-level response similarity. 
For ownership induction, first-order gate/up update signatures are computed from calibration gradients.

The induced topology is stored explicitly as a topology artifact rather than being regenerated during recovery training.

\paragraph{MoP calibration provenance.}
The final MoP topology is constructed using the same calibration pipeline as the controlled topology studies. Calibration examples are sampled from the mixed Stage-1 training pool rather than evaluation benchmarks. The dataset sampler uses a bucketed reservoir strategy with random seed 42. Response alignment uses 256 sampled examples, with 195 completing the alignment forward pass. Update-signature extraction uses a separate 128-example calibration draw, of which 109 samples produce valid image-loss gradients and contribute signatures. The resulting alignment and signature artifacts are stored explicitly and reused during topology construction. The final Row-8 model differs from learned-topology ablations only in the topology selection rule, while sharing the same calibration source and intermediate artifacts.

\paragraph{Routed-token coverage diagnostic.}
An additional analysis of 198 valid calibration samples across all 28 layers finds that 52 samples (26.3\%) have at least one zero-token expert in at least one layer; zero-coverage sample-layer-expert positions account for 0.505\% of the total. After aggregation over subsets of approximately 50 samples, all routed-gradient cosines are defined. Thus, the observed coverage gaps concern per-sample signatures, whereas common-token probing provides matched inputs independently of routing masks. This diagnostic is reported separately from the topology-construction calibration statistics above.

\section{Task Rendering and Standard Evaluation Protocols}
\label{app:task_protocols}

The final Vision-Cheers checkpoint and the controlled continuation models share the referring- and instance-\allowbreak{}segmentation protocols below. Depth ablations use NYUv2, with dataset-specific evaluation settings described in Appendix~\ref{app:nyuv2_ablation_protocol}.
\paragraph{Generation protocol.}
Segmentation predictions use the image-generation target branch at $512\times512$ with 50 steps, text/image guidance scales 8.0/2.0, and $\alpha=0.7$. The DIODE benchmark uses $512\times512$ predictions, 80 steps, guidance scales 7.5/1.5, and $\alpha=0.3$. The sampling-schedule coefficient $\alpha$ maps time $\tau$ to $\tau'=\alpha\tau/[1+(\alpha-1)\tau]$.

\subsection{Referring Segmentation}
\label{app:standard_referring_protocol}
The standard RefCOCO validation evaluation traverses all 3,811 referring-query records in \path{refseg_refcoco_unc_val.jsonl}, with split \texttt{val}, no random subsampling, and evaluation limit 0 (unrestricted). Each JSONL record corresponds to one query. Distributed evaluation partitions the records deterministically and writes predictions as \texttt{<id>.png}. Both the final checkpoint and the controlled continuation models use preprocessing pipeline \texttt{refseg\_t192\_c0} and \path{benchmarks/RefSeg/eval_refseg.py}. The completed evaluation reports zero missing predictions.

The prompt requests a white foreground object on a black background; inference uses maximum sequence length 120. Ground-truth masks are rasterized from COCO annotations, with positive values denoting foreground. RGB predictions are averaged across channels and thresholded strictly above 192 on the 0--255 scale, with no small-component removal. Binary predictions are resized to the ground-truth dimensions by nearest-neighbor interpolation. For $N$ evaluated queries with predicted and ground-truth foreground sets $\hat Y_n,Y_n$, cumulative IoU in percent is
\begin{equation}
    \operatorname{cIoU}
    =100\times
    \frac{\sum_{n=1}^{N}|\hat Y_n\cap Y_n|}
    {\sum_{n=1}^{N}|\hat Y_n\cup Y_n|}.
    \label{eq:referring_ciou}
\end{equation}
The evaluator's gIoU is the arithmetic mean of query IoUs: $\operatorname{gIoU}=100N^{-1}\sum_{n=1}^N |\hat Y_n\cap Y_n|/|\hat Y_n\cup Y_n|$. For an empty ground-truth mask, query IoU is one only when the prediction is also empty, and zero otherwise. RefCOCO validation contains no such negative queries. The evaluator skips missing predictions and excludes them from $N$, recording their count alongside evaluated and size-corrected predictions. The completed RefCOCO evaluation has zero missing predictions, so all 3,811 manifest queries contribute to the metrics.

\subsection{Monocular Depth Evaluation}
\label{app:depth_evaluation_protocol}

\paragraph{NYUv2 evaluation protocol.}
\label{app:nyuv2_ablation_protocol}

The final Vision-Cheers checkpoint and the controlled continuation, ownership, and routing comparisons use the NYUv2 relative-depth evaluation protocol below, reporting AbsRel and $\delta_1$ in percent. Internal comparisons share these evaluation settings; external reference scores retain their published protocols.

We evaluate on the 654-image NYUv2 Eigen test split. Raw 16-bit depth maps are decoded from millimeters to meters. Valid pixels satisfy $10^{-3}<d<10$ m and are further restricted by the Eigen crop (rows 45:471 and columns 41:601). Predictions are resized to the $640\times480$ ground-truth resolution using nearest-neighbor interpolation. Predicted outputs are interpreted as relative disparity before per-image alignment. Following the relative-depth evaluation protocol, each prediction is independently aligned to inverse ground-truth depth using least-squares scale and shift estimation in disparity space. The aligned disparity is converted back to depth and clipped to the valid range. AbsRel and $\delta_1$ are computed per image over valid pixels and averaged across images. No hole-filled ground truth or additional filtering pipeline is used.

\paragraph{DIODE evaluation protocol.}

The DIODE evaluation in the final-checkpoint benchmark suite uses the complete \path{diode_val.jsonl} manifest with \texttt{env=all}, containing 771 records (325 indoor and 446 outdoor images). The protocol uses \path{benchmarks/DepthBench/eval_depth.py}, least-squares scale-and-shift alignment, and no additional preprocessing pipeline. The completed evaluation covers all 771 records with zero missing predictions.

Valid pixels are determined by the provided mask with threshold above 0.5 and finite positive ground-truth depth values; images with fewer than 100 valid pixels are skipped. Predicted RGB channels are averaged and divided by 255 to obtain a relative-depth scalar. Predictions are resized to the ground-truth resolution using nearest-neighbor interpolation. A least-squares scale and shift are fitted on valid pixels in depth space, followed by clipping predictions to $[0.6,80]$\,m.

For image $n$, let $V_n$ denote valid pixels, $\hat d_{n,j}$ the aligned and clipped prediction, and $d_{n,j}$ the ground truth. The two reported metrics are
\begin{equation}
    \mathrm{AbsRel}_n=\frac{1}{|V_n|}\sum_{j\in V_n}\frac{|\hat d_{n,j}-d_{n,j}|}{d_{n,j}},\qquad
    \delta_{1,n}=\frac{1}{|V_n|}\sum_{j\in V_n}\mathbf1\!\left[\max\!\left(\frac{\hat d_{n,j}}{d_{n,j}},\frac{d_{n,j}}{\hat d_{n,j}}\right)<1.25\right].
    \label{eq:depth_metrics}
\end{equation}

Both metrics are averaged equally across images and multiplied by 100 for reporting. The result keys \texttt{abs} and \texttt{delta1\_acc} correspond to these quantities. The evaluator skips missing or failed predictions rather than assigning zero. The completed DIODE evaluation contains no missing predictions and evaluates all 771 images under the shared protocol.

\section{Partition Induction and Analysis Protocols}
\label{app:operator_analysis}
The MoP topology analysis uses the seed-42 Vision-Cheers-1M checkpoint with $K=3$, $G=4$. The topology is induced using the calibration protocol described in Appendix~\ref{app:training_objective}.
Thresholds are $-0.02$ for full sharing and $0.02$ for pair sharing, with at most two shared groups per layer. The analysis model uses the common initialization procedure in Appendix~\ref{app:method_details}, followed by 1,000 recovery steps with fixed $\Phi$ and $\lambda_{\mathrm{dist}}=1$. Table~\ref{tab:layer_group_topology} lists every saved recovery ownership decision in $\Phi$ used in the controlled continuation analysis. The MoP topology is constructed from the corresponding Stage-1 specialization checkpoint using the same alignment and ownership induction pipeline described above. The resulting ownership topology is fixed during Stage-2 recovery.

\subsubsection*{Parameter counts in the controlled continuation setting.}
\label{app:controlled_parameter_counts}
The Vision-Cheers-1M analysis model has 3,985,570,313 unique parameters: 2,337,964,553 non-residual weights excluding embeddings, 233,373,696 tied token-embedding weights, 129,024 router weights, and 1,414,103,040 unique residual weights. Replacing its unique residual count by one 578,027,520-parameter Top-1 path gives 3,149,494,793 active parameters. Restoring all disjoint residual copies gives 4,305,549,833 unique model parameters. The difference is 319,979,520 parameters, or 7.432\% of the disjoint whole-model count, corresponding to an 18.5\% residual-only reduction. These topology-specific counts underlie the controlled comparison and ownership analysis.

\begin{table}[t]
    \centering
    \caption{Ownership partitions of the Vision-Cheers-1M analysis model. All layer, group, and expert indices are one-based. Each entry uses the partition notation in Sec.~\ref{sec:primitive_ownership}; $1|2|3$ means independent gate/up copies. Down projections remain expert-specific.}
    \label{tab:layer_group_topology}
    \small
    \begin{tabular}{rcccc}
        \toprule
        Layer & $g=1$ & $g=2$ & $g=3$ & $g=4$ \\
        \midrule
        1 & $123$ & $1|2|3$ & $123$ & $1|2|3$ \\
        2 & $123$ & $1|2|3$ & $1|2|3$ & $23|1$ \\
        3 & $1|2|3$ & $123$ & $1|2|3$ & $123$ \\
        4 & $1|2|3$ & $123$ & $123$ & $1|2|3$ \\
        5 & $1|2|3$ & $13|2$ & $1|2|3$ & $123$ \\
        6 & $1|2|3$ & $123$ & $123$ & $1|2|3$ \\
        7 & $1|2|3$ & $1|2|3$ & $12|3$ & $123$ \\
        8 & $1|2|3$ & $1|2|3$ & $123$ & $123$ \\
        9 & $123$ & $123$ & $1|2|3$ & $1|2|3$ \\
        \midrule
        10 & $1|2|3$ & $123$ & $1|2|3$ & $13|2$ \\
        11 & $1|2|3$ & $123$ & $1|2|3$ & $1|2|3$ \\
        12 & $13|2$ & $12|3$ & $1|2|3$ & $1|2|3$ \\
        13 & $123$ & $1|2|3$ & $1|2|3$ & $12|3$ \\
        14 & $1|2|3$ & $1|2|3$ & $23|1$ & $123$ \\
        15 & $12|3$ & $1|2|3$ & $123$ & $1|2|3$ \\
        16 & $1|2|3$ & $123$ & $1|2|3$ & $12|3$ \\
        17 & $13|2$ & $1|2|3$ & $123$ & $1|2|3$ \\
        18 & $1|2|3$ & $123$ & $1|2|3$ & $123$ \\
        19 & $13|2$ & $1|2|3$ & $123$ & $1|2|3$ \\
        \midrule
        20 & $1|2|3$ & $123$ & $123$ & $1|2|3$ \\
        21 & $123$ & $1|2|3$ & $123$ & $1|2|3$ \\
        22 & $123$ & $1|2|3$ & $1|2|3$ & $123$ \\
        23 & $123$ & $1|2|3$ & $123$ & $1|2|3$ \\
        24 & $1|2|3$ & $123$ & $123$ & $1|2|3$ \\
        25 & $23|1$ & $123$ & $1|2|3$ & $1|2|3$ \\
        26 & $1|2|3$ & $123$ & $1|2|3$ & $123$ \\
        27 & $1|2|3$ & $1|2|3$ & $123$ & $123$ \\
        28 & $1|2|3$ & $1|2|3$ & $1|2|3$ & $1|2|3$ \\
        \bottomrule
    \end{tabular}
\end{table}

\paragraph{Analysis definitions.}
Let $d_g$ be the width of group $g$, so $\sum_g d_g=d_{\mathrm{op}}$. Define $\operatorname{scope}(\phi)$ as full, subset, or specific when $|\phi|=1$, $1<|\phi|<K$, or $|\phi|=K$, respectively. The width-weighted fraction of scope $s$ at layer $\ell$ is
\begin{equation}
    Q_s^\ell=\frac{1}{d_{\mathrm{op}}}\sum_{g=1}^{G}d_g\mathbf{1}[\operatorname{scope}(\phi_{\ell,g})=s].
    \label{eq:scope_fraction}
\end{equation}
Let $\kappa^{\mathrm{gu}}_{\ell,g}$ count one gate/up group and $\kappa^{\mathrm{down}}_{\ell,g}$ one expert-specific down group, excluding the router. For the gate/up-only topology,
\begin{equation}
    P_{\mathrm{total}}^{\mathrm{res}}=\sum_{\ell\in\mathcal L_r}\sum_{g=1}^{G}\left(|\phi_{\ell,g}|\kappa^{\mathrm{gu}}_{\ell,g}+K\kappa^{\mathrm{down}}_{\ell,g}\right),\quad
    P_{\mathrm{active}}^{\mathrm{res}}=\sum_{\ell\in\mathcal L_r}\sum_{g=1}^{G}\left(\kappa^{\mathrm{gu}}_{\ell,g}+\kappa^{\mathrm{down}}_{\ell,g}\right).
    \label{eq:residual_parameter_counts}
\end{equation}
Let $P_{\mathrm{base}}$ include the non-residual model and routers. Then $P_{\mathrm{active}}=P_{\mathrm{base}}+P_{\mathrm{active}}^{\mathrm{res}}$, $P_{\mathrm{total}}=P_{\mathrm{base}}+P_{\mathrm{total}}^{\mathrm{res}}$, and fully materializing every expert gives $P_{\mathrm{materialized}}=P_{\mathrm{base}}+K P_{\mathrm{active}}^{\mathrm{res}}$. Here $P_{\mathrm{total}}$ counts distinct parameters under shared ownership; $P_{\mathrm{materialized}}$ counts tensor elements after expanding shared expert references, with the same non-residual representation. The total logical residual-parameter reduction from disjoint ownership is
\begin{equation}
    R_{\mathrm{res}}=1-\frac{P_{\mathrm{total}}^{\mathrm{res}}}{K P_{\mathrm{active}}^{\mathrm{res}}}.
    \label{eq:unique_reduction}
\end{equation}
Let $B_{\ell,g}(k)$ denote the block containing expert $k$. Their width-weighted gate/up ownership overlap is
\begin{equation}
    \Omega_{k,k'}^\ell=\frac{1}{d_{\mathrm{op}}}\sum_{g=1}^{G}d_g\mathbf{1}[B_{\ell,g}(k)=B_{\ell,g}(k')].
    \label{eq:expert_parameter_overlap}
\end{equation}
\begin{table*}[t]
    \centering
    \caption{Primitive ownership structure in the controlled continuation setting. Left: gate/up ownership fractions (\%) by layer band. Right: shared gate/up width for each expert pair, expressed as $\bar\Omega$ averaged over all 28 layers on a 0--1 scale. Full, Subset, and Route-specific denote fully shared, subset-shared, and route-specific ownership. Figure~\ref{fig:ownership_topology} shows their layer--primitive positions.}
    \label{tab:app_topology_summary}
    \small
    \begin{minipage}[t]{0.49\textwidth}
        \centering
        \textbf{Layerwise ownership (\%)}\\[2pt]
        \begin{tabular}{lrrr}
            \toprule
            Layers & Full & Subset & Route-specific \\
            \midrule
            1--9 & 41.67 & 8.33 & 50.00 \\
            10--19 & 25.00 & 22.50 & 52.50 \\
            20--28 & 41.67 & 2.78 & 55.56 \\
            \midrule
            All & 35.71 & 11.61 & 52.68 \\
            \bottomrule
        \end{tabular}
    \end{minipage}
    \hfill
    \begin{minipage}[t]{0.47\textwidth}
        \centering
        \textbf{Expert overlap $\bar\Omega$}\\[2pt]
        \begin{tabular}{lrrr}
            \toprule
            & $E_1$ & $E_2$ & $E_3$ \\
            \midrule
            $E_1$ & 1.0000 & 0.4018 & 0.4018 \\
            $E_2$ & 0.4018 & 1.0000 & 0.3839 \\
            $E_3$ & 0.4018 & 0.3839 & 1.0000 \\
            \bottomrule
        \end{tabular}
    \end{minipage}
\end{table*}

\paragraph{Layerwise ownership and overlap.}
For descriptive summaries, layers 1--9, 10--19, and 20--28 form bands of 9, 10, and 9 layers. Their full/pair/specific counts are $(15,3,18)$ out of 36 groups, $(10,9,21)$ out of 40, and $(15,1,20)$ out of 36. Fractions in Table~\ref{tab:app_topology_summary} use these distinct denominators. Expert-overlap entries $(\bar\Omega_{1,2},\bar\Omega_{1,3},\bar\Omega_{2,3})$ are $(0.4444,0.4444,0.4444)$, $(0.3500,0.3500,0.2750)$, and $(0.4167,0.4167,0.4444)$ for the three bands. Full-model averages weight all 28 layers equally rather than weighting the three bands equally. Equal group widths make count fractions equivalent to width-weighted fractions. The 53 non-specific groups satisfy the layer-wise sharing budget $b=2$, which allows at most $28\times2=56$ shared groups; compatibility selects their membership and ownership scope within this budget.

The shared gate/up width fraction $\Omega_{k,k'}^\ell$ (Equation~\ref{eq:expert_parameter_overlap}) averages to $\bar\Omega_{1,2}=\bar\Omega_{1,3}=0.4018$ and $\bar\Omega_{2,3}=0.3839$ across layers. These values quantify structural ownership overlap. Expert-specific down projections map the shared features into each route's residual response.

\paragraph{Parameter efficiency.}
We quantify parameter efficiency using $P_{\mathrm{active}}$, $P_{\mathrm{total}}$, and the logical residual-parameter reduction $R_{\mathrm{res}}$ in Equation~\ref{eq:unique_reduction}, at unchanged active residual width and nominal inference FLOPs.

\paragraph{Group-granularity scan.}
With $K=3$ fixed, Table~\ref{tab:granularity_scan} varies the within-expert group count $G$ at layer 13 on a fixed token pool. The pairwise columns report mean per-group response cosine, distinct from the update compatibility in Equation~\ref{eq:gradient_compatibility}. Let $A_G(k,k')$ denote this response statistic for experts $k,k'$; the relative correspondence margin is $D=A_G(1,3)-A_G(1,2)$. The reported margins range from 0.064 to 0.069 for $G=2$--10. At the operating point $G=4$, each group has 1,120 channels and the $E_1$--$E_3$ cosine is 0.263, retaining approximately 94.3\% of the whole-expert value 0.279. The separate downstream comparison of $G=1$, $G=4$ and $G=8$ is reported in Appendix~\ref{app:additional_controls}.

\begin{table}[t]
    \centering
    \caption{Group-granularity scan at layer 13 on a fixed token pool. $G=1$ is the whole-expert reference; $D$ measures the relative pairwise correspondence after decomposition.}
    \label{tab:granularity_scan}
    \small
    \setlength{\tabcolsep}{6pt}
    \begin{tabular}{rrrrrr}
        \toprule
        $G$ & Group width & $E_1$--$E_2$ & $E_1$--$E_3$ & $E_2$--$E_3$ & $D$ \\
        \midrule
        1 & 4480 & 0.212 & 0.279 & 0.112 & -- \\
        2 & 2240 & 0.205 & 0.273 & 0.110 & 0.069 \\
        4 & 1120 & 0.195 & 0.263 & 0.107 & 0.067 \\
        5 & 896 & 0.191 & 0.256 & 0.104 & 0.065 \\
        8 & 560 & 0.179 & 0.245 & 0.100 & 0.066 \\
        10 & 448 & 0.174 & 0.238 & 0.096 & 0.064 \\
        \bottomrule
    \end{tabular}
\end{table}

\paragraph{Group alignment and signatures.}
Alignment and signature extraction use the calibration protocol in Appendix~\ref{app:training_objective}. Output responses determine group correspondence. Candidate experts receive common token states and upstream residual gradients, and Equation~\ref{eq:gradient_signature} concatenates only their gate/up gradient blocks for ownership selection. Recovery binds gate/up parameters while leaving each aligned down projection independent.

\paragraph{Continuation runs.}
The continued-disjoint, random, fixed-partial, and MoP runs use the settings in Table~\ref{tab:capacity_results_full}. Each retains its ownership structure for 1,000 training steps while adapting its parameters and router.

\paragraph{Analysis scope and reproducibility.}
We analyze calibration-set compatibility and the saved seed-42 MoP topology, including all 112 layer-group assignments, ownership counts, and unique residual parameters before and after tying. Calibration and recovery settings are given in Appendix~\ref{app:training_objective}, and selector hyperparameters in Appendix~\ref{app:partition_selector}. The routing examples below provide qualitative illustrations of this model.

\subsection{Task-Conditioned Hard-Routing Visualization}
\label{app:routing_visualization}
\begin{figure*}[p]
\centering
\includegraphics[width=\textwidth,height=0.88\textheight,keepaspectratio]{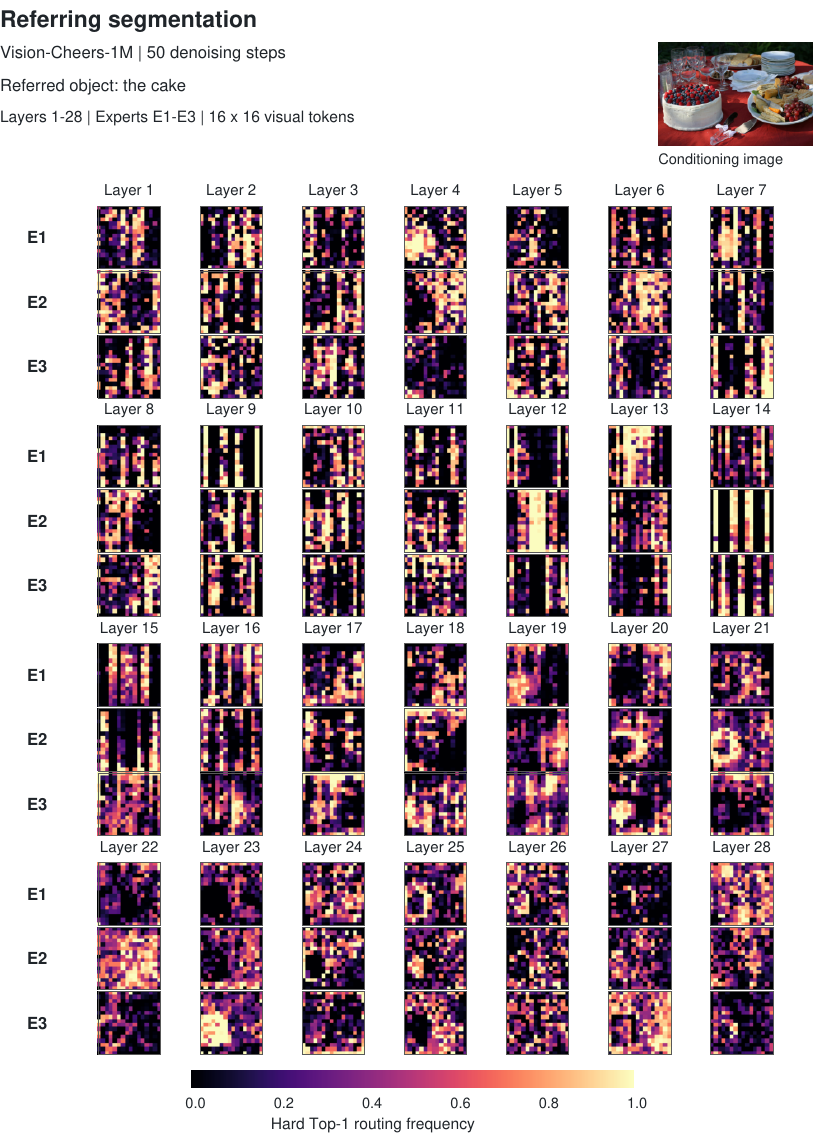}
\caption{\textbf{Referring segmentation: qualitative hard Top-1 routing in the Vision-Cheers-1M analysis model.} Each map gives the fraction of 50 denoising steps selecting one expert at each visual token. All 28 layers and three experts are shown with one-based indices and a common $[0,1]$ scale.}
\label{fig:routing_referring}
\end{figure*}

\begin{figure*}[p]
\centering
\includegraphics[width=\textwidth,height=0.88\textheight,keepaspectratio]{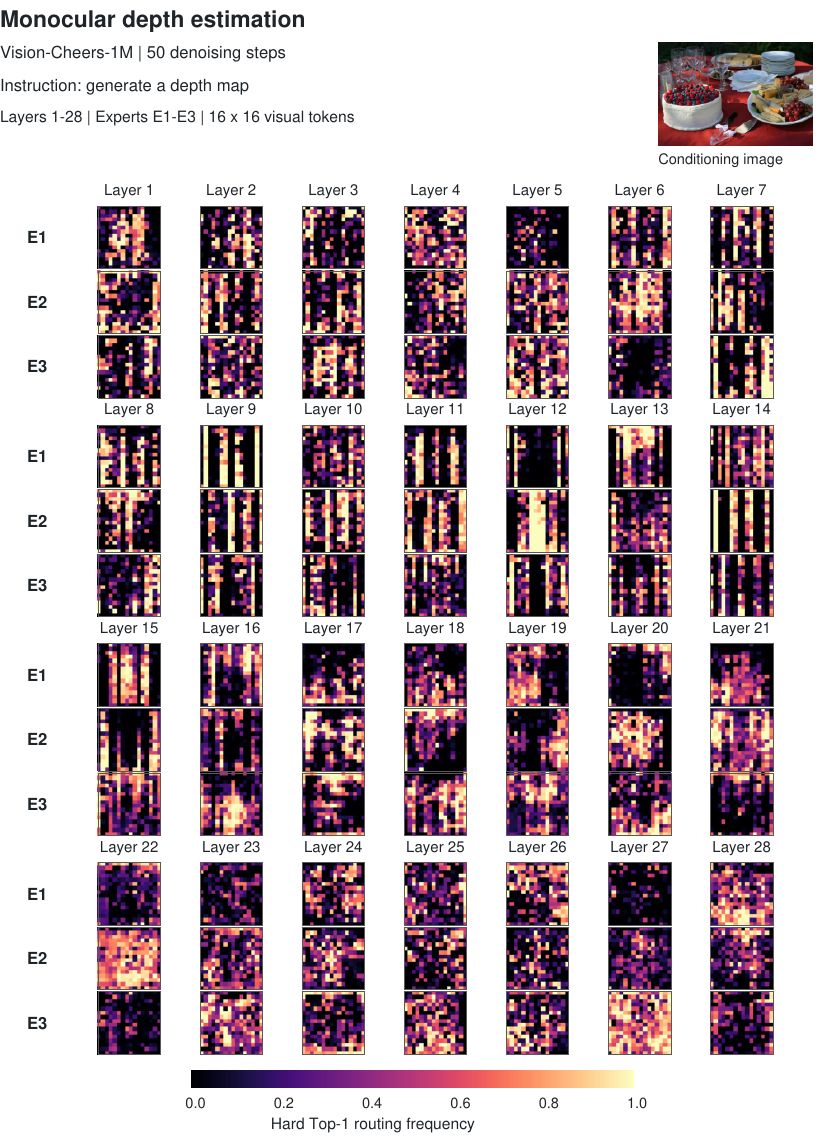}
\caption{\textbf{Monocular depth estimation: qualitative hard Top-1 routing in the Vision-Cheers-1M analysis model.} Each $16\times16$ map shows expert-selection frequency over 50 denoising steps, with one-based layer and expert indices and a common $[0,1]$ scale.}
\label{fig:routing_depth}
\end{figure*}

Figures~\ref{fig:routing_referring}--\ref{fig:routing_depth} qualitatively illustrate how the Vision-Cheers-1M analysis model uses its fixed expert-level routes during generation. The same conditioning image is paired with instructions for referring segmentation, category-conditioned instance segmentation, and monocular depth estimation.

For each visual token and expert, the heatmap records the fraction of 50 denoising steps selecting that expert. All maps use a $16\times16$ visual-token grid, a common $[0,1]$ color scale, and one-based layer and expert indices. The visualizations use 50 steps for each task, while the DIODE benchmark protocol uses 80 steps.

\subsection{Hungarian Alignment Statistics}
\label{app:alignment_statistics}

MoP performs Hungarian matching to establish primitive correspondence across independently specialized experts before ownership induction. 
To examine whether this alignment merely preserves the original group ordering, we report the resulting permutations across all routed layers.

We use expert 0 as the reference expert and align the other two experts to it. This subsection uses zero-based artifact indices; expert 0 corresponds to expert 1 in the main text.
There are 28 routed layers, resulting in 56 expert-to-reference assignments. 
An assignment is considered identity only when the complete primitive permutation equals the original ordering $[0,1,2,3]$.

\begin{table}[h]
\centering
\caption{Hungarian alignment statistics.}
\begin{tabular}{lcc}
\toprule
Statistic & Value \\
\midrule
Routed layers & 28 \\
Reference expert & Expert 0 \\
Aligned experts & Expert 1, Expert 2 \\
Expert-level assignments & 56 \\
Identity assignments & 1 \\
Non-identity assignments & 55 \\
Non-identity rate & 98.21\% \\
Primitive correspondences & 224 \\
Moved primitive groups & 175 \\
Primitive movement rate & 78.13\% \\
\bottomrule
\end{tabular}
\end{table}

The complete expert-level assignment statistics are shown below.

\begin{table}[h]
\centering
\caption{Expert-to-reference Hungarian assignment statistics.}
\begin{tabular}{lccc}
\toprule
Expert pair & Identity & Non-identity & Non-identity rate \\
\midrule
E0--E1 & 0/28 & 28/28 & 100.00\% \\
E0--E2 & 1/28 & 27/28 & 96.43\% \\
\midrule
Overall & 1/56 & 55/56 & 98.21\% \\
\bottomrule
\end{tabular}
\end{table}

These statistics show that Hungarian alignment substantially changes primitive correspondence after specialization rather than simply recovering the original group ordering. 
These statistics describe group reassignment.

\section{Training Data Composition}
\label{app:final_training_data}

This appendix details the final-model data pools summarized in Table~\ref{tab:experiment_settings}. The approximately 38M corpus has aggregate stream statistics of 38.27M entries (Table~\ref{tab:stage1_data}); its 1,770,538-record targeted subset supplies Stage-2 continuation. Appendix~\ref{app:final_training_procedure} gives final-model optimization settings, while Appendix~\ref{app:training_objective} describes the ablation study.

\subsection{Training Stream Composition}
\label{app:data_composition}

The final Vision-Cheers training stream contains 38.27M training records. 
We use the term ``record'' because the count refers to JSONL training entries rather than unique images or unique annotations. 
Multiple records may correspond to the same image with different tasks, prompts, or annotations.

\begin{table}[h]
\centering
\caption{Composition of the 38.27M training stream.}
\begin{tabular}{lc}
\toprule
Component & Number of records \\
\midrule
Main multimodal mixture & 28,268,990 \\
Replay stream & 10,000,000 \\
\midrule
Total training records & 38,268,990 \\
\bottomrule
\end{tabular}
\end{table}

The replay component is a fixed appended record stream rather than an online experience replay mechanism. 
It contributes 10M additional training records while preserving the original task mixture.

\begin{table}[h]
\centering
\caption{Task composition of the final training stream.}
\begin{tabular}{lc}
\toprule
Task category & Records \\
\midrule
Understanding & 2,758,521 \\
Generation & 2,758,460 \\
Referring segmentation / grounding & 10,682,039 \\
Instance segmentation & 11,035,092 \\
Depth estimation & 11,034,878 \\
\midrule
Total & 38,268,990 \\
\bottomrule
\end{tabular}
\end{table}

Exact JSON-level duplicate analysis shows that the training stream contains repeated records introduced by the construction procedure. 
Therefore, the 38.27M number should be interpreted as training-record occurrences.

\subsection{Stage 1: General Multimodal Training}
\label{app:stage1_data}

The Stage-1 stream combines a 28.27M main pool and a 10M replay stream. The main portion approximately follows repeated cycles with the nominal understanding/generation/referring-segmentation/instance-segmentation/depth ratio $1:1:4:4:4$. Replay and a small residual tail produce the aggregate distribution in Table~\ref{tab:stage1_data}; the complete stream does not strictly follow the nominal cycle ratio. The replay stream reuses selected samples from its replay pool.

\begin{table}[t]
    \centering
    \caption{Stage-1 general multimodal training stream. Sample counts and fractions are rounded; displayed task fractions sum to 99.9\% because of rounding.}
    \label{tab:stage1_data}
    \begin{tabular}{lrr}
        \toprule
        Task & Samples & Fraction \\
        \midrule
        Multimodal understanding & 2.76M & 7.2\% \\
        Image generation & 2.76M & 7.2\% \\
        Referring segmentation & 10.68M & 27.9\% \\
        Category-conditioned instance segmentation & 11.04M & 28.8\% \\
        Monocular depth estimation & 11.03M & 28.8\% \\
        \midrule
        Total & 38.27M & 100\% \\
        \bottomrule
    \end{tabular}
\end{table}

\subsection{Stage 2: Targeted Dense-Prediction Subset}
\label{app:stage2_data}

The Stage-2 sampling pool contains 1,770,538 records drawn from the approximately 38M corpus, organized into 126,467 deterministic cycles of 14 samples each (Table~\ref{tab:stage2_data}). Every cycle contains one understanding sample, one generation sample, and four samples from each of the three dense-prediction task families, giving the exact ratio $1:1:4:4:4$. Targeted continuation increases exposure to dense prediction while retaining understanding and generation examples.

\begin{table}[t]
    \centering
    \caption{Stage-2 sampling-pool composition within the approximately 38M corpus. Counts are exact and sum to 1,770,538 records across 126,467 cycles.}
    \label{tab:stage2_data}
    \begin{tabular}{lrr}
        \toprule
        Task & Samples & Samples per cycle \\
        \midrule
        Multimodal understanding & 126,467 & 1 \\
        Image generation & 126,467 & 1 \\
        Referring segmentation & 505,868 & 4 \\
        Category-conditioned instance segmentation & 505,868 & 4 \\
        Monocular depth estimation & 505,868 & 4 \\
        \bottomrule
    \end{tabular}
\end{table}

\subsection{Final-Checkpoint Training Procedure}
\label{app:final_training_procedure}

\paragraph{Stage 1: Disjoint residual-expert specialization.}
Stage 1 trains these disjoint experts and their router on the multimodal corpus for 48,196 optimization steps with global batch size 800. The learning-rate schedule includes levels of $1\times10^{-4}$ and $5\times10^{-5}$, a constant phase at $2\times10^{-5}$, and a subsequent cosine phase with a reported learning-rate value of $5\times10^{-6}$. The resulting Stage-1 specialization checkpoint supplies the source experts for MoP construction and frozen recovery teachers.

\paragraph{Stage 2: MoP construction and recovery.}
Starting from the Stage-1 specialization checkpoint, offline construction applies response alignment, gate/up update compatibility, and the hierarchical threshold selector. Selected gate/up weights are consolidated and bound while each route retains its aligned down projection. Fixed-ownership recovery then runs for 1,000 steps with global batch size 800 and learning rate $2\times10^{-5}$, giving 800,000 sample presentations drawn from the pool in Table~\ref{tab:stage2_data}. The resulting model is the final Vision-Cheers checkpoint.

\begin{figure}[t]
  \centering
  \includegraphics[width=\linewidth]{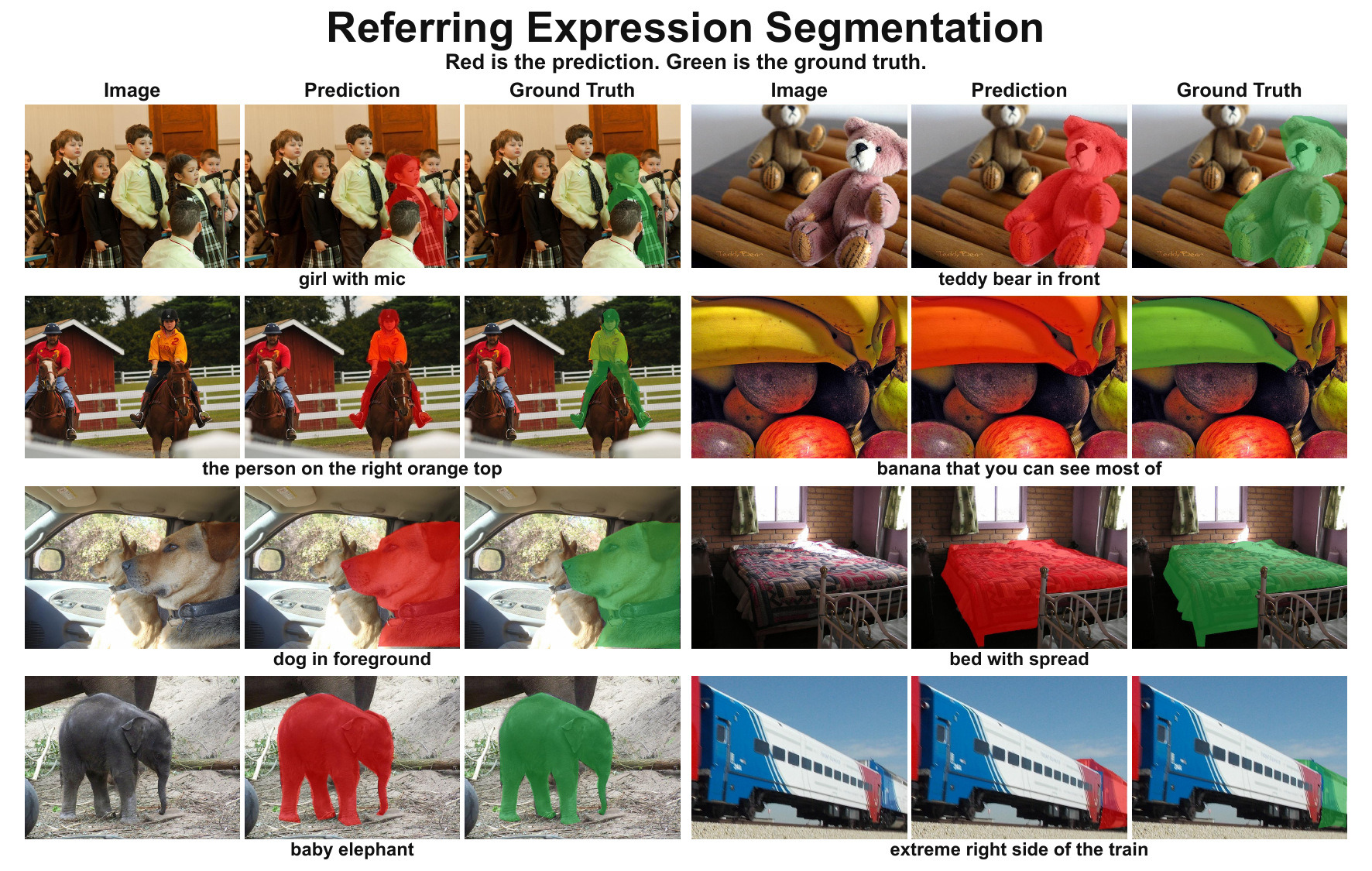}
  \caption{\textbf{Referring expression segmentation} on RefCOCO.
  Columns are the image, the prediction, and the ground truth.}
  \label{fig:app-refcoco}
\end{figure}

\begin{figure}[t]
  \centering
  \includegraphics[width=\linewidth]{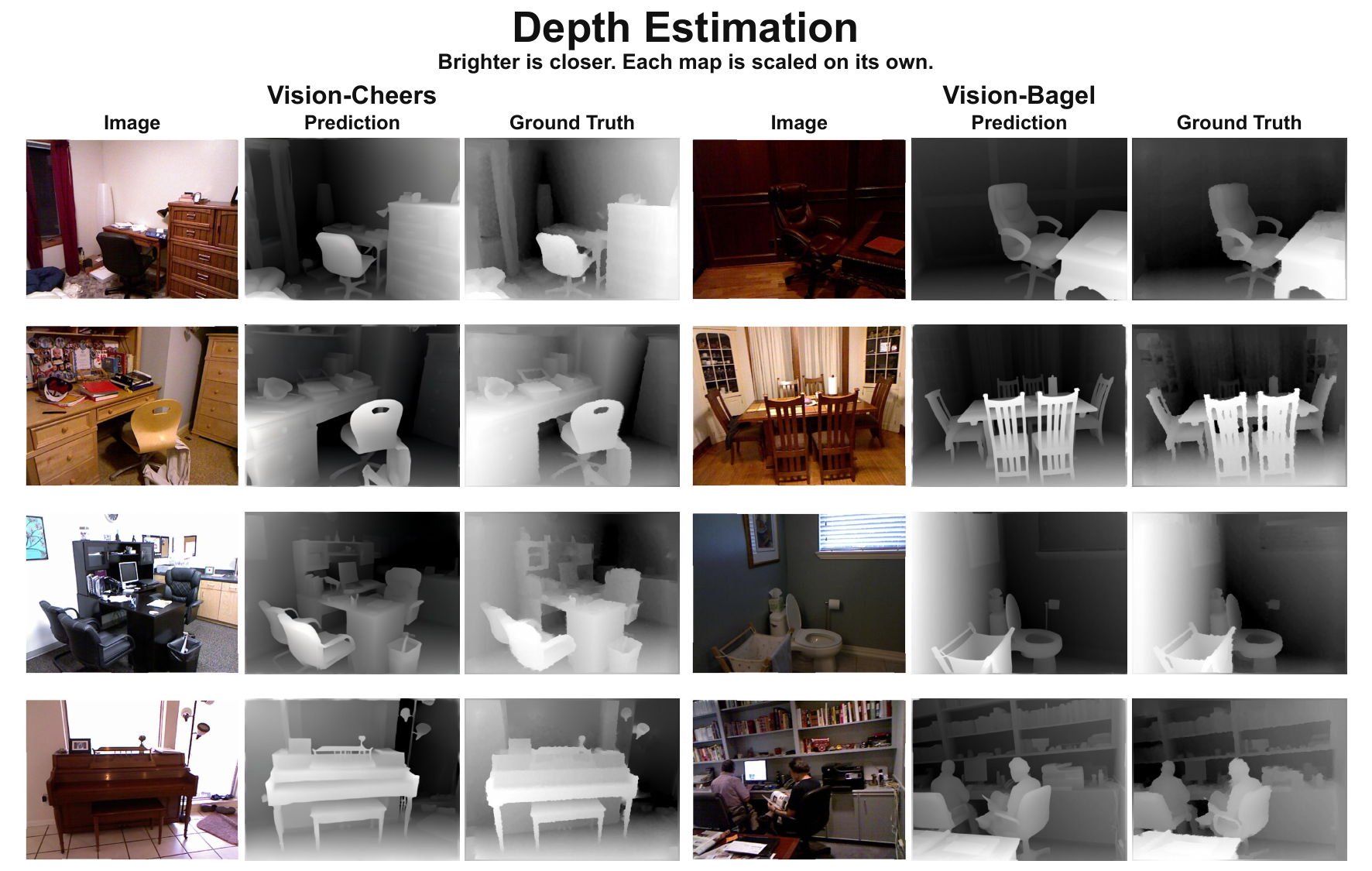}
  \caption{\textbf{Depth estimation} on NYUv2.
  The left four examples are Vision-Cheers and the right four are Vision-Bagel.
  Brighter means closer.}
  \label{fig:app-depth}
\end{figure}

\section{Qualitative Results}
\label{app:qualitative}

Figures~\ref{fig:app-refcoco} and~\ref{fig:app-depth} are qualitative outputs from the checkpoints reported in the main tables.
Referring segmentation uses the 38-M training Vision-Cheers.
The depth figure compares Vision-Cheers and Vision-Bagel on NYUv2.

\subsection{Referring Expression Segmentation}

Each row is one referring expression.
Prediction is overlaid in red and ground truth in green.
``Girl with mic'' selects the child holding the microphone and leaves the surrounding children out.
``Teddy bear in front'' keeps the nearer bear and excludes the one behind it.
``Extreme right side of the train'' restricts the mask to the rightmost car.
Boundaries are coarser than the ground-truth contours.

\subsection{Depth Estimation}

Columns are the image, the prediction, and the ground truth.
Brighter values are closer.
Each depth map is scaled on its own, so the figure compares structure rather than metric range.
Vision-Cheers keeps the chair in front of the desk and the piano body with its bench.
Vision-Bagel gives sharper chair silhouettes, while the bathroom window becomes a saturated bright region.

\end{document}